\pdfoutput=1
\documentclass[10pt,twocolumn,letterpaper]{article}

\usepackage{cvpr}      
\usepackage{tikz}
\usepackage{colortbl}
\usetikzlibrary{arrows.meta,positioning,calc,decorations.pathmorphing,shapes.misc,fit,backgrounds}
\usepackage{multirow}
\usepackage{amsthm}
\usepackage{microtype}
\usepackage{algorithm}
\usepackage{algpseudocode}
\usepackage{placeins}
\definecolor{cvprblue}{rgb}{0.21,0.49,0.74}
\usepackage[pagebackref,breaklinks,colorlinks,allcolors=cvprblue]{hyperref}

\definecolor{cS}{HTML}{E07A5F}      
\definecolor{cC}{HTML}{2A9D8F}      
\definecolor{cP}{HTML}{2E86C1}      
\definecolor{cK}{HTML}{2A9D8F}      
\definecolor{cG}{HTML}{64748B}      
\definecolor{cV}{HTML}{7C6BA0}      
\definecolor{cN}{HTML}{EDA48F}      
\definecolor{cA}{HTML}{EA9E88}      
\definecolor{cF}{HTML}{E6A85C}      
\definecolor{cR}{HTML}{C987A8}      
\definecolor{cDM}{HTML}{8A9BB0}     
\definecolor{cRep}{HTML}{7CCBB6}    
\definecolor{bpSkyBg}{HTML}{EBF5FB}   
\definecolor{bpCoralBg}{HTML}{FEF2EB} 
\definecolor{bpMintBg}{HTML}{E9F7EF}  
\definecolor{bpLavBg}{HTML}{F3F0FA}   
\definecolor{bpCream}{HTML}{FAF9F6}   
\definecolor{bpBorder}{HTML}{DCE3EC}  
\definecolor{bpInk}{HTML}{2D3748}     
\definecolor{bpMuted}{HTML}{64748B}   
\makeatletter\@ifpackageloaded{colortbl}{\newcommand{\ourrow}{\rowcolor{bpSkyBg}}\newcommand{\ourcell}{\cellcolor{bpSkyBg}}}{\newcommand{\ourrow}{}\newcommand{\ourcell}{}}\makeatother

\newcommand{\method}{MOSAIC\xspace}  
\newcommand{\portfolio}{\method}  

\newcommand{\base}{{\color{cC}base}\xspace}

\newcommand{\Cov}{\mathrm{Cov}}

\newcommand{\E}{\mathbb{E}}

\DeclareMathOperator*{\argmax}{arg\,max}

\providecommand{\comp}[1]{\textbf{\textcolor{cvprblue}{#1}}}

\def\isarxiv{1}
\newif\ifEsix \Esixfalse
\newif\ifcrossguide \crossguidefalse
\newif\ifmethodclaim \methodclaimtrue
\newif\ifhuman \humanfalse

\newif\ifcomphybrid \comphybridfalse
\newif\ifcomprouter \comproutertrue
\newif\ifcompfilter \compfilterfalse
\providecommand{\portfolio}{corridor portfolio\xspace}

\ifcrossguide
  
\else
  
\fi

\newtheoremstyle{splain}{4pt}{4pt}{\itshape}{}{\bfseries}{.}{.5em}{}
\newtheoremstyle{supright}{4pt}{4pt}{\normalfont}{}{\bfseries}{.}{.5em}{}
\theoremstyle{splain}
\newtheorem{theorem}{Theorem}
\newtheorem{proposition}[theorem]{Proposition}
\newtheorem{lemma}[theorem]{Lemma}
\theoremstyle{supright}
\newtheorem{definition}[theorem]{Definition}
\newtheorem{remark}[theorem]{Remark}
\theoremstyle{plain}

\title{Correct, but All the Same:\\Reward-Tuned Image Models Lose Variety They Don't Have to Lose}

\author{
Imad Eddine Marouf\\[2pt]
T\'el\'ecom Paris, Institut Polytechnique de Paris, Palaiseau, France
}

\begin{document}
\twocolumn[{%
  \renewcommand\twocolumn[1][]{#1}%
  \vspace{-1.0em}
  \maketitle
  \vspace{-2.4em}
  \IfFileExists{figures/teaser_auto.tex}{
\newcommand{\teaserPrompt}{a photo of a boat}
\newcommand{\teaserK}{8}
\newcommand{\teaserTop}{28}
\newcommand{\teaserElig}{111}
\newcommand{\teaserCandRank}{6}
\newcommand{\teaserNCands}{6}
\newcommand{\teaserImgNote}{images shown are new 1024 px samples from the same settings and seed indices, re-scored; aggregate metrics are computed at 512 px (the Flow-GRPO setting)}
\newcommand{\teaserLoraStat}{8/8 correct, 2 distinct, DreamSim 0.12}
\newcommand{\teaserPortfolioStat}{8/8 correct, 7 distinct, DreamSim 0.55}
\newcommand{\teaserNFE}{1.00}
\newcommand{\teaserPsub}{124}
\newcommand{\teaserBaseSeeds}{64}
\newcommand{\teaserMinBase}{8}
\newcommand{\teaserDebt}{1.95 [1.65, 2.24]}
\newcommand{\teaserDebtPct}{39\%}
\newcommand{\teaserIdeal}{4.96}
\newcommand{\teaserTuned}{3.01}
\newcommand{\teaserMosaic}{4.83}
\newcommand{\teaserMosaicAcc}{96.2}
\newcommand{\teaserRepaid}{93\%}
\newcommand{\teaserMosaicNFE}{1.00}
\newcommand{\teaserStrongestRef}{the best single setting}
\newcommand{\teaserMenu}{19 settings + 4 prompt-rewrite members}
\newcommand{\teaserSelected}{prompt rewrites at LoRA strength 0.5 for all 8 images}
\newcommand{\teaserSelectedSingle}{true}
\newcommand{\teaserGainBest}{-0.01 [-0.11, +0.07]}
\newcommand{\teaserGainPV}{+0.53 [+0.31, +0.68]}
\newcommand{\teaserGainStrongest}{-0.01 [-0.11, +0.07]}
\providecommand{\teaserRelGainEight}{22\%}
\providecommand{\teaserRelGainBestEight}{9\%}
\providecommand{\teaserGainBestEight}{+0.31 [-0.00, +0.60]}
\providecommand{\teaserRelGainSixteen}{28\%}
\providecommand{\teaserRelGainBestSixteen}{11\%}
\providecommand{\teaserGainBestSixteen}{+0.50 [-0.10, +1.05]}
}{}
\begin{center}
\captionsetup{type=figure}
\includegraphics[width=\textwidth]{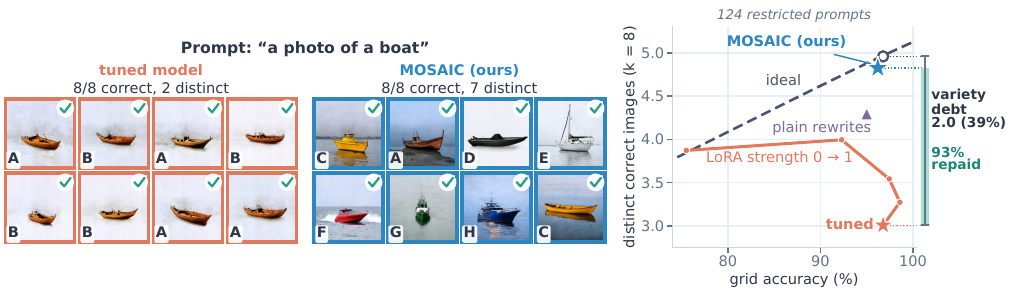}
\captionof{figure}{\textbf{Reward tuning loses variety; \portfolio repays most of it.} \emph{Left:} all boats are correct, yet the tuned model repeats two layouts while \portfolio draws seven (1024\,px renders, same settings/seeds).
\emph{Right:} on the \teaserPsub{} restricted prompts, the tuned model owes \teaserDebtPct{} \emph{variety debt}; \portfolio selects rewrites at LoRA 0.5 (LoRA 0.75 on all 150 prompts) and repays \teaserRepaid{} at 1$\times$ compute.}
\label{fig:teaser}
\end{center}

  \vspace{-0.5em}
}]

\begin{abstract}
Text-to-image users ask for grids of options that are both correct and different. Reward tuning raises accuracy, yet
correct images collapse: eight boats from a tuned model are all correct, only two distinct. Accuracy and pass@$k$ miss this
loss. Yet for flat correctness rewards under marginal image KL, the optimum preserves base variety among correct images
(online GRPO decays effective KL weight toward zero near accuracy 1; no-KL takes a normative $\beta{\to}0$ reference;
preference rewards grade correct images and reference base variety). A model's equal-accuracy shortfall is its \emph{variety
debt}. Across 12 public models, 5/12 lose distinct correct images at $k{=}8$ (4/12 Holm; 6/12 at $k{\le}16$) vs.\ 0/12
pass@8 after Holm, and debt reaches 39\%. We introduce \portfolio, a training-free calibration protocol over an
architecture-adapted menu ($|\mathcal{J}|{=}15\text{--}23$, or compact 7--8) at 1$\times$ compute. On accuracy-only targets
across six models, \portfolio gains 9--76\% over tuned (93\% no-KL debt repaid, beating 8$\times$ best-of-$N$), matching the
best reference; under ${\ge}75\%$ preference retention, single rewrites fail the floor and \portfolio's mixes significantly
beat every feasible single setting ($+1.25$ FLUX PickScore, $+0.26\text{--}0.29$ SDXL DPO).
\ifdefined\isarxiv
Code: \url{https://github.com/IemProg/MOSAIC}.
\else
Code will be released.
\fi
\end{abstract}

\section{Introduction}
\label{sec:intro}
\IfFileExists{figures/teaser_auto.tex}{
\newcommand{\teaserPrompt}{a photo of a boat}
\newcommand{\teaserK}{8}
\newcommand{\teaserTop}{28}
\newcommand{\teaserElig}{111}
\newcommand{\teaserCandRank}{6}
\newcommand{\teaserNCands}{6}
\newcommand{\teaserImgNote}{images shown are new 1024 px samples from the same settings and seed indices, re-scored; aggregate metrics are computed at 512 px (the Flow-GRPO setting)}
\newcommand{\teaserLoraStat}{8/8 correct, 2 distinct, DreamSim 0.12}
\newcommand{\teaserPortfolioStat}{8/8 correct, 7 distinct, DreamSim 0.55}
\newcommand{\teaserNFE}{1.00}
\newcommand{\teaserPsub}{124}
\newcommand{\teaserBaseSeeds}{64}
\newcommand{\teaserMinBase}{8}
\newcommand{\teaserDebt}{1.95 [1.65, 2.24]}
\newcommand{\teaserDebtPct}{39\%}
\newcommand{\teaserIdeal}{4.96}
\newcommand{\teaserTuned}{3.01}
\newcommand{\teaserMosaic}{4.83}
\newcommand{\teaserMosaicAcc}{96.2}
\newcommand{\teaserRepaid}{93\%}
\newcommand{\teaserMosaicNFE}{1.00}
\newcommand{\teaserStrongestRef}{the best single setting}
\newcommand{\teaserMenu}{19 settings + 4 prompt-rewrite members}
\newcommand{\teaserSelected}{prompt rewrites at LoRA strength 0.5 for all 8 images}
\newcommand{\teaserSelectedSingle}{true}
\newcommand{\teaserGainBest}{-0.01 [-0.11, +0.07]}
\newcommand{\teaserGainPV}{+0.53 [+0.31, +0.68]}
\newcommand{\teaserGainStrongest}{-0.01 [-0.11, +0.07]}
\providecommand{\teaserRelGainEight}{22\%}
\providecommand{\teaserRelGainBestEight}{9\%}
\providecommand{\teaserGainBestEight}{+0.31 [-0.00, +0.60]}
\providecommand{\teaserRelGainSixteen}{28\%}
\providecommand{\teaserRelGainBestSixteen}{11\%}
\providecommand{\teaserGainBestSixteen}{+0.50 [-0.10, +1.05]}
}{}

People rarely want a single image from a text-to-image model: interfaces show grids of four, designers explore dozens of
layouts, and synthetic training needs varied correct examples. From $k$ images, users want at least one correct
(pass@$k$~\cite{chen2021codex}) and several that differ. Two correct images are \emph{distinct} when a user tells them apart
at a glance (\eg object layout or an open colour); their expected count in a grid is its \emph{correct variety}. Ask a
reward-tuned model for ``a photo of a boat'' eight times: all are correct, only two distinct (\cref{fig:teaser}).

Reward tuning is the standard way to improve prompt following, via policy
gradients~\cite{black2024ddpo,fan2023dpok,liu2025flowgrpo,xue2025dancegrpo,wang2025prefgrpo}, reward
backprop~\cite{xu2023imagereward,clark2024draft,shen2025srpo}, preference optimization~\cite{wallace2024diffusiondpo} or
forward-process objectives~\cite{zheng2026diffusionnft}, on preference models~\cite{kirstain2023pickapic,wu2023hpsv2} or
verifiers~\cite{ghosh2023geneval,lin2024vqascore,kamath2025geneval2}. On GenEval, Flow-GRPO~\cite{liu2025flowgrpo} lifts
Stable Diffusion~3.5 Medium (SD3.5-M)~\cite{esser2024sd3} from 63\% to 92\%, yet narrows what it
draws~\cite{liu2025flowgrpo,barcelo2024hrf,liu2025diversegrpo,he2025gardo,liu2026drift,bao2026renft}.

Standard metrics miss this loss: accuracy and pass@$k$ reward eight identical boats equally;
LPIPS~\cite{zhang2018lpips}, DreamSim~\cite{fu2023dreamsim} and Vendi~\cite{friedman2023vendi} ignore correctness; and
base comparisons confound variety with accuracy. Yet the objective clarifies three regimes: (i) for flat correctness rewards
under marginal image KL, the optimum reweights the base by reward~\cite{uehara2024finetuning}, preserving base proportions
among correct images~\cite{gxchen2026klmodecollapse}---RL trainers regularize path KL (upper-bounding image KL and matching
under memoryless schedules~\cite{domingoenrich2025adjoint}), while online GRPO's variance normalization decays effective KL
weight toward zero as accuracy nears 1; (ii) without KL ($\beta{=}0$), the $\beta{\to}0$ limit is a normative equal-accuracy
reference; (iii) graded preference rewards sharpen correct images, referencing base variety. \emph{Variety debt} is the
distinct correct images a model lacks against this equal-accuracy ideal.

\begin{figure*}[t]
  \centering
  \includegraphics[width=\textwidth]{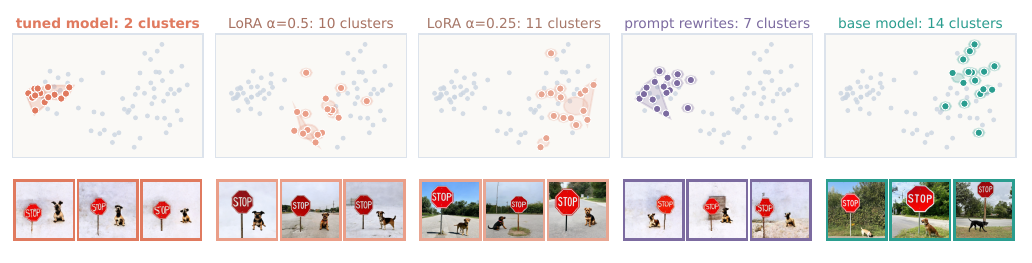}
  \caption{\textbf{The tuned model's correct images are nearly one picture; other settings still draw the others.} For
  ``a photo of a stop sign and a dog'', each panel maps one setting's 16 images (seeds 0--15, all correct; coloured) among all settings'
  correct images (grey) in a 2-D DINOv2 view and counts its DINOv2 clusters: 2 for the tuned model, 10 and 11 for the LoRA at
  $\alpha{=}0.5$ and $0.25$, 7 for prompt rewrites, 14 for the base.}
  \label{fig:modemap}
\end{figure*}

We audit 12 public reward-tuned models of SD3.5-M, FLUX.1-dev~\cite{bfl2024flux} and SDXL~\cite{podell2024sdxl} across
compositional, OCR and preference rewards.
\emph{First, tuning loses substantial variety at matched accuracy:} KL Flow-GRPO beats its base yet owes 14--20\% of the
zero-debt ideal, and no-KL SD3.5-M owes 39\% against the equal-accuracy reference. Pass@$k$ misses this: at $k{=}8$, 5/12 primary pairs lose distinct
correct images uncorrected (4/12 Holm-corrected; 6 under DINOv2) while 0/12 lose pass@8 after Holm; OCR is the exception.
\emph{Second, collapse is systematic.} Debt grows with LoRA strength, and three tuned SD3.5-M models converge on a
\emph{shared default layout}, placing the first-named object on the left in 46--65\% of correct images vs.\ 12\% base
(FLUX.1-dev: 12\%$\to$41\%).
\emph{Third, lost images remain reachable, but no single fix works everywhere.} Lower LoRA strength and prompt rewrites
draw them (\cref{fig:modemap}); rewrites hurt counting and position, while lower LoRA restores counting.

We propose \textbf{\portfolio}\ (\textbf{M}ixing \textbf{O}perating \textbf{S}ettings \textbf{A}cross \textbf{I}mage
\textbf{C}ells), a diagnostic framework and training-free, model-specific calibration protocol over an architecture-adapted
menu ($|\mathcal{J}|{=}15\text{--}23$ settings, reducible to 7--8). Given an accuracy target (and optional quality floor), it
picks on 50--75 calibration prompts ($P/2$) the single setting or multi-setting mix maximizing distinct correct images, then
samples new prompts at one call per image.

On SD3.5-M GenEval no-KL, \portfolio picks rewrites at LoRA~0.75, drawing 4.49 distinct correct images at $k{=}8$ (vs.\ 2.93
tuned, 3.66 best-of-$N$ at 8$\times$) and repaying 93\% of restricted-prompt debt (vs.\ 66\% plain rewrites). Across six
models on accuracy-only targets, plain rewrites miss the target on four, while \portfolio adapts per model to gain 9--76\%
over tuned, matching the oracle best reference without prior knowledge. Crucially, under joint preference-quality retention
($\ge$75\% of tuned$-$base gain), every single rewrite setting violates the floor, so \portfolio's multi-setting mixes
significantly beat the best feasible single setting ($+1.25{\pm}0.21$ FLUX PickScore; $+0.26\text{--}0.29$ SDXL DPO). Our
\textbf{contributions} are threefold:
\begin{itemize}[nosep,leftmargin=*]
  \item \textbf{Reward tuning loses correct variety unnecessarily.} We formalize \emph{variety debt} across three reward
  regimes (including GRPO's dynamic KL decay), audit 12 public models, and release the protocol.
  \item \textbf{The loss is systematic but reversible.} Separately tuned models converge on a left-to-right layout, yet
  lost base modes remain reachable at sampling time via model-specific fixes.
  \item \textbf{\portfolio calibrates sampler selection per model without retraining.} It matches the oracle best reference
  on accuracy-only targets and significantly outperforms every feasible single setting via mixes under quality constraints.
\end{itemize}

\section{Related work}
\label{sec:related}

\paragraph{Reward tuning and lost variety.}
The KL-regularized optimum of reward tuning is the base tilted by the
reward~\cite{uehara2024finetuning,domingoenrich2025adjoint}; tuned models over-optimize~\cite{zhang2024tdpo} and
narrow~\cite{jena2025elucidating,tan2026perceptual}; DivGenBench measures this ``preference mode
collapse''~\cite{chen2026d2align}. Training-time fixes add group bonuses~\cite{liu2025diversegrpo,liu2026drift,borse2026disco},
regularizers~\cite{he2025gardo,passaro2026dfr,li2026tmpo}, a corrected reward~\cite{chen2026d2align} or set-level
rewards~\cite{onoda2026maxk,li2026distreward}; ReNFT~\cite{bao2026renft} fine-tunes on alternatives exposed by base
steps. In language models, DivPO~\cite{lanchantin2025divpo} and DARLING~\cite{li2025darling} reward diverse correct answers
during training. These works compare diversity over all images and retrain; we count correct variety against the objective's optimum
(\cref{sec:tilt}) and freeze both models.

\paragraph{Diverse sampling, and mixing base and tuned models.}
One model is diversified by condition annealing~\cite{sadat2024cads}, interval or projected
guidance~\cite{kynkaanniemi2024interval,sadat2025apg}, orthogonalized stochastic updates~\cite{wu2025oscar}, repulsion within a batch or from
references~\cite{corso2024particle,morshed2025diverseflow,kirchhof2025spell,lu2024procreate,bhat2026featureguidance},
minority guidance~\cite{um2024minority}, Vendi score guidance~\cite{askarihemmat2024vsg}, subset selection~\cite{parmar2026group}, initial-noise selection or
optimization~\cite{guo2024initno,xu2024goodseed,zhou2025goldennoise,kim2026cno,harrington2026nevertoolate}, or prompt
rewriting~\cite{hao2023promptist,datta2023promptexpansion,yun2025pag,um2025minorityprompt}. The closest training-free method,
SatisDive~\cite{zhai2026satisdive}, steers candidates to clear a reward floor and the batch to clear a diversity cutoff; \portfolio
allocates the grid across samplers at a target accuracy. Sequential Monte Carlo samplers such as FK
steering~\cite{singhal2025fk} and DAS~\cite{kim2025das} draw from the reward-tilted base, the optimum our yardstick
is built on, at several particles per image. Between a base and its tuned
model, weights can be interpolated~\cite{wortsman2022wiseft,rame2023rewardedsoups,jena2025elucidating}, predictions mixed
or extrapolated~\cite{liu2024dera,manujith2026deradiff,jin2025rlg,karras2024autoguidance}, and denoisers switched along
the trajectory~\cite{balaji2022ediffi,sorokin2025imagerefl,anil2026pgraft,li2025mixgrpo}; mixtures of generators beat
every member on kernel diversity~\cite{rezaei2025mixtureucb,jafari2026dakucb}. Each method fixes one sampler per grid,
scored at $k{=}1$ or by correctness-blind diversity; we make each a setting and select among them by distinct correct images at a target
accuracy (\cref{sec:composition}).

\paragraph{Measuring correct variety.}
Precision/recall~\cite{kynkaanniemi2019improved}, coverage~\cite{naeem2020density},
Vendi~\cite{friedman2023vendi,ospanov2025scendi}, LPIPS~\cite{zhang2018lpips}, DreamSim~\cite{fu2023dreamsim} and
attribute benchmarks~\cite{rassin2024grade,albuquerque2025diversity} ignore correctness;
GenEval~\cite{ghosh2023geneval,kamath2025geneval2}, TIFA~\cite{hu2023tifa}, DSG~\cite{cho2024dsg} and
VQAScore~\cite{lin2024vqascore} check it per image, and VISOR$_n$~\cite{gokhale2022visor} and pass@$k$ per grid. In language models, RLHF lowers output diversity~\cite{kirk2024rlhfdiversity}, though less so among outputs that pass a quality bar~\cite{shypula2025diversity}, NoveltyBench counts
distinct answers~\cite{zhang2025noveltybench}, RL narrows pass@$k$ at large
$k$~\cite{yue2025limit,wu2025invisibleleash}, a reward uniform over correct answers ignores their
diversity~\cite{gxchen2026klmodecollapse,lochab2026ucpo}, and a test-time sample budget is split across models or modes~\cite{wu2026modc}.

\providecommand{\hLm}{h_{\mathrm{L},m}}\providecommand{\hBm}{h_{\mathrm{B},m}}
\providecommand{\FLm}{F_{\mathrm{L},m}}\providecommand{\FBm}{F_{\mathrm{B},m}}
\providecommand{\KL}{\mathrm{KL}}
\section{Variety debt, and how to repay it}
\label{sec:method}

\begin{figure*}[t]
\centering
\begin{tikzpicture}[
  font=\sffamily\scriptsize, >={Stealth[length=4.2pt,width=3.6pt]}, x=1cm, y=1cm,
  panel/.style={draw=bpBorder, rounded corners=4pt, line width=0.6pt, fill=bpCream},
  ptitle/.style={font=\sffamily\footnotesize\bfseries, text=bpInk, anchor=north west, inner sep=0pt},
  ghead/.style={font=\sffamily\scriptsize\itshape, text=bpMuted, anchor=base, inner sep=0pt},
  flow/.style={->, line width=1.15pt, cP!85},
  slot/.style={draw=white, line width=0.55pt, rounded corners=1.2pt, inner sep=0pt},
]
\newcommand{\mchip}[4]{%
  \node[draw=bpBorder, line width=0.45pt, rounded corners=2pt, fill=white, minimum width=2.32cm, minimum height=0.31cm,
        inner sep=0pt] at (#1,#2) {};
  \fill[#3!88, rounded corners=0.9pt] ($(#1,#2)+(-1.09,-0.09)$) rectangle ++(0.18,0.18);
  \node[anchor=west, inner sep=0pt, text=bpInk] at ($(#1,#2)+(-0.85,0)$) {#4};}
\newcommand{\mslot}[4]{%
  \node[slot, fill=#4!78, draw=#4!35, line width=0.4pt, minimum size=#3cm] at (#1,#2) {};
  \fill[white, opacity=0.92] ($(#1,#2)+(-0.40*#3,-0.36*#3)$) -- ++(0.28*#3,0.38*#3) -- ++(0.16*#3,-0.16*#3)
        -- ++(0.18*#3,0.28*#3) -- ++(0.18*#3,-0.50*#3) -- cycle;
  \fill[white, opacity=0.92] ($(#1,#2)+(0.20*#3,0.22*#3)$) circle (0.08*#3);}
\draw[panel] (0,0) rectangle (1.75,2.80);
\node[ptitle] at (0.12,2.66) {(a)\enspace Input};
\node[align=center, text=bpInk] at (0.875,1.85) {prompt};
\node[align=center, text=bpInk] at (0.875,1.30) {grid size $k$};
\node[align=center, text=bpInk] at (0.875,0.66) {target grid\\[-1pt]accuracy $A^\star$};
\draw[panel] (2.12,0) rectangle (9.48,2.80);
\node[ptitle] at (2.24,2.66) {(b)\enspace Menu $\mathcal J$ of settings};
\node[ghead] at (3.39,2.02) {base $\leftrightarrow$ tuned};
\node[ghead] at (5.81,2.02) {diversity methods};
\node[ghead] at (8.23,2.02) {prompt rewrites};
\mchip{3.39}{1.78}{cC}{base}
\mchip{3.39}{1.40}{cF}{base, then tuned}
\mchip{3.39}{1.02}{cR}{tuned, then base}
\mchip{3.39}{0.64}{cA}{LoRA at other $\alpha$}
\mchip{3.39}{0.26}{cS}{tuned model}
\mchip{5.81}{1.78}{cDM}{interval guidance}
\mchip{5.81}{1.40}{cDM}{CADS}
\mchip{5.81}{1.02}{cDM}{particle guidance}
\mchip{5.81}{0.64}{cDM}{SDE noise}
\mchip{5.81}{0.26}{cDM}{guidance scale}
\mchip{8.23}{1.78}{cV}{plain rewrites}
\mchip{8.23}{1.40}{cV}{at LoRA 0.75}
\mchip{8.23}{1.02}{cV}{at LoRA 0.5}
\mchip{8.23}{0.64}{cV}{colour-free}
\node[font=\sffamily\fontsize{5.8}{6.8}\selectfont, text=bpMuted] at (8.23,0.26) {colour-free: GenEval only};
\draw[panel, draw=cP!65, line width=0.7pt, fill=bpSkyBg] (9.85,0) rectangle (14.35,2.80);
\node[ptitle, text=cP] at (9.97,2.66) {(c)\enspace Select shares $s$};
\node[anchor=west, inner sep=0pt, text=bpInk] at (9.97,2.17) {$\max_s$\ \textcolor{cP}{$\Cov_k(s)$}\ \ \text{s.t.}\ \ \textcolor{bpMuted}{$A_k(s)\ge A^\star$}};
\node[anchor=west, inner sep=0pt, font=\sffamily\fontsize{5.6}{6.6}\selectfont, text=bpMuted] at (9.97,1.87) {greedy fill on calibration prompts (1$\times$ call/image)};
\draw[cP!22, line width=0.5pt] (9.97,1.66) -- (14.23,1.66);
\node[anchor=west, inner sep=0pt, font=\sffamily\fontsize{6.3}{7.2}\selectfont\bfseries, text=bpInk] at (9.97,1.42) {GenEval, no KL};
\node[anchor=east, inner sep=0pt, font=\sffamily\fontsize{6.1}{7}\selectfont\bfseries, text=cV] at (14.23,1.42) {8$\times$ rewrites @0.75};
\foreach \i in {0,...,7}
  \node[slot, fill=cV!78, draw=cV!35, line width=0.4pt, minimum width=0.49cm, minimum height=0.29cm] at (10.26+\i*0.525,1.10) {};
\node[anchor=west, inner sep=0pt, font=\sffamily\fontsize{6.3}{7.2}\selectfont\bfseries, text=bpInk] at (9.97,0.68) {SDXL DPO};
\node[anchor=east, inner sep=0pt, font=\sffamily\fontsize{6.1}{7}\selectfont\bfseries] at (14.23,0.68) {\textcolor{cS}{6$\times$ tuned} \textcolor{bpMuted}{$+$} \textcolor{cC}{2$\times$ base}};
\foreach \i/\c in {0/cS,1/cS,2/cS,3/cS,4/cS,5/cS,6/cC,7/cC}
  \node[slot, fill=\c!78, draw=\c!35, line width=0.4pt, minimum width=0.49cm, minimum height=0.29cm] at (10.26+\i*0.525,0.36) {};
\draw[panel] (14.72,0) rectangle (17.16,2.80);
\node[ptitle] at (14.84,2.66) {(d)\enspace Grid ($k{=}8$)};
\node[font=\sffamily\fontsize{6.2}{7}\selectfont, text=bpMuted] at (15.94,2.27) {GenEval, no KL};
\foreach \i in {0,...,7} {
  \pgfmathtruncatemacro{\r}{\i/4}
  \pgfmathtruncatemacro{\cc}{mod(\i,4)}
  \mslot{15.295+\cc*0.43}{1.95-\r*0.43}{0.40}{cV}
}
\draw[bpBorder, line width=0.5pt] (14.88,1.25) -- (17.00,1.25);
\node[font=\sffamily\fontsize{6.2}{7}\selectfont, text=bpMuted] at (15.94,1.08) {SDXL DPO};
\foreach \i/\c in {0/cS,1/cS,2/cS,3/cS,4/cS,5/cS,6/cC,7/cC} {
  \pgfmathtruncatemacro{\r}{\i/4}
  \pgfmathtruncatemacro{\cc}{mod(\i,4)}
  \mslot{15.295+\cc*0.43}{0.76-\r*0.43}{0.40}{\c}
}
\draw[flow] (1.77,1.40) -- (2.10,1.40);
\draw[flow] (9.50,1.40) -- (9.83,1.40);
\draw[flow] (14.37,1.40) -- (14.70,1.40);
\ifEsix\node[text=cP] at (5.81,-0.22) {$+$ trained LoRA strengths (\cref{sec:trained})};\fi
\end{tikzpicture}
\caption{\textbf{\method\ (ours) is a model-specific selection protocol over an architecture-adapted menu.}
Given grid size $k$ and target accuracy $A^\star$ (a), \method\ evaluates an architecture-adapted menu $\mathcal J$ ($15\text{--}23$ settings: base/tuned corridor, diversity samplers, and prompt rewrites; b) on calibration prompts to choose grid shares $s$ maximizing distinct correct images $\Cov_k(s)$ subject to $A_k(s)\ge A^\star$ (c), sampling new prompts at 1$\times$ call/image (d). On accuracy-only targets, it picks a single setting on 4/6 models (\eg 8$\times$ rewrites@0.75 on SD3.5-M no-KL) and mixes tuned and base on 2/6 (\eg 6T+2B on SDXL DPO).}
\label{fig:method}
\end{figure*}
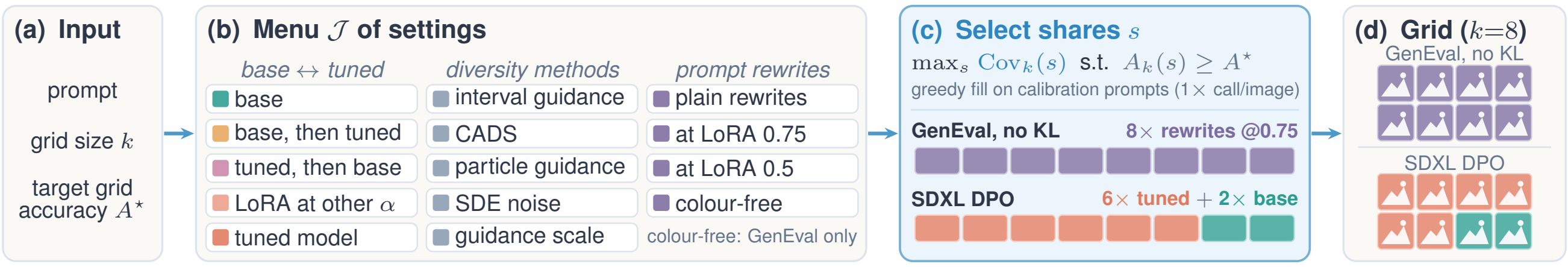

\subsection{Counting distinct correct images}
\label{sec:protocol}
\label{sec:members}

\paragraph{Modes.} A \emph{verifier} flags correct images in a grid of $k$ seeds. We partition them into \emph{modes}
(\cref{fig:modemap}): for GenEval, relative box position (\texttt{POSITION\_THRESHOLD}${=}0.1$) and area-ratio
($\{<0.5,0.5\text{--}2,>2\}$) for $\ge2$ classes, or $3{\times}3$ cell and area fraction ($\{<0.1,0.1\text{--}0.35,>0.35\}$)
for one class, plus CLIP 10-colour labels (0.3) on open colours; for OCR, $3{\times}3$ union-box cell, case and DINOv2
($\tau{=}0.26$); for open prompts, Qwen3-VL answers on style, setting, framing, light and open colour. DINOv2 ($\tau{=}0.34$)
and DreamSim ($\tau{=}0.37$) clusters serve as checks (specs and thresholds: supplementary \cref{sec:supp-measure}).

\paragraph{\comp{Correct variety}.} A grid's \emph{correct variety} $\Cov_k$ is the expected number of distinct correct
images in a grid of $k$; \emph{grid accuracy} $A_k$ is the expected share of correct images. Each mode counts with the
probability that the grid holds at least one of its images, so with a single mode $\Cov_k$ is pass@$k$. With $c_m$ of
$n{=}16$ images per prompt in mode $m$,
\begin{equation}
  \label{eq:est}
  \widehat{\Cov}_k=\sum_{m}\Bigl[1-\tbinom{n-c_m}{k}\big/\tbinom{n}{k}\Bigr]
\end{equation}
is unbiased for every $k\le n$~\cite{chen2021codex}. If 12 of 16 images show layout A, 2 show layout B and 2 are wrong,
pass@4 is 1 and $\widehat{\Cov}_4=1.45$: a user nearly always sees A and sees B less than half the time.

\paragraph{Held-out judge.} Since the verifier is often the training reward, Soft-TIFA (Qwen3-VL)~\cite{kamath2025geneval2} re-judges SD3.5-M GenEval.

\subsection{What the objective asks for}
\label{sec:tilt}

Reward tuning with a KL penalty~\cite{black2024ddpo,fan2023dpok,liu2025flowgrpo} maximizes expected reward $r$ minus
$\beta\,\KL(\pi\|p_0)$. Per prompt, the optimal distribution over images $y$ is the reward-tilted base,
\begin{equation}
  \label{eq:tilt}
  \pi^\star(y)=p_0(y)\,e^{r(y)/\beta}/Z .
\end{equation}
A flat correctness reward gives every correct image $y$ the same weight $e^{r(y)/\beta}$, so the optimum is more accurate
and keeps the base's proportions among correct images~\cite{gxchen2026klmodecollapse}; its correct variety and pass@$k$ can
only rise. Yet KL protects variety weakly: dropping modes holding half of the base's correct mass costs only
$\log2\approx0.7$ nats (proofs: \cref{sec:supp-tilt}).

\paragraph{Three regimes and GRPO KL decay.} (i)~\emph{Flat correctness under KL:} \cref{eq:tilt} holds under marginal image
KL (binary verifiers, OCR, strict GenEval). RL trainers regularize path KL, which upper-bounds image KL by data processing
(keeping our mode-deletion bound) and matches \cref{eq:tilt} under memoryless schedules~\cite{domingoenrich2025adjoint}
(\cref{s:rem-pathkl}). Moreover, online GRPO~\cite{liu2025flowgrpo} normalizes rewards by per-prompt standard deviation
$\sigma_x(\pi){=}\sqrt{p_\pi(x)(1{-}p_\pi(x))}$ at fixed $\beta$, scaling effective KL weight to
$\beta_{\mathrm{eff}}(x;\pi){=}\beta\sqrt{p_\pi(x)(1{-}p_\pi(x))}{\to}0$ as $p_\pi(x){\to}1$ (\cref{s:rem-grpo}),
explaining why KL-regularized Flow-GRPO still loses 14--20\% variety on high-accuracy prompts. (ii)~\emph{No-KL
($\beta{=}0$):} unregularized tuning is indifferent among $100\%$-accurate policies, so $\beta{\to}0$ is a \emph{normative
equal-accuracy reference}. (iii)~\emph{Preference rewards:} PickScore~\cite{kirstain2023pickapic} grades correct images
(6\% ESS at the released recipe), so shortfall is measured relative to the base's variety rather than a zero-debt optimum.

\subsection{Variety debt}
\label{sec:debt}

Picture a model right as often as tuned model $L$ on every prompt, drawing correct images like the base. Its correct variety
is the \emph{ideal} $R_k(L)$, and $L$'s shortfall is its \comp{variety debt}:
\begin{equation}
  \label{eq:debt}
  \begin{gathered}
  R_k(L)=\E_x\sum_m\bigl[1-(1-p_L(x)\,\rho_{0,m}(x))^k\bigr],\\
  \mathrm{Debt}_k(L)=R_k(L)-\Cov_k(L),
  \end{gathered}
\end{equation}
where $p_L(x)$ is $L$'s accuracy on $x$ and $\rho_{0,m}(x)$ is the base's mode-$m$ share among correct images. Debt never
charges higher accuracy, vanishes at the flat-reward optimum, is estimated unbiasedly on prompts where the base has
$\ge k$ correct images (\emph{restricted prompts}), and bounds all-prompt debt from below (\cref{sec:supp-tilt}; base vs.\
base on disjoint seeds gives $+0.004$ at $k{=}4$).

\subsection{MOSAIC: select the samplers of a grid}
\label{sec:corridors}
\label{sec:split}
\label{sec:composition}
\label{sec:router}

\portfolio (Mixing Operating Settings Across Image Cells; \cref{fig:method}) repays debt without retraining: on calibration
prompts, it picks \comp{grid shares} $s$ (allocating $s_j$ of $k$ slots to menu setting $j\in\mathcal J$) maximizing
distinct correct images subject to target grid accuracy $A^\star$ (\eg tuned $-$ 2 pts; \cref{sec:exp-setup}). Single
settings are a special case; \portfolio mixes only when a mix scores higher.

\begin{algorithm}[t]
\caption{\portfolio: fitting the grid shares $s$}
\label{alg:portfolio}
\small
\algrenewcommand{\algorithmiccomment}[1]{\hfill{\color{cG}\(\triangleright\)~#1}}
\begin{algorithmic}[1]
\Require {\color{cP}\textbf{menu}} $\mathcal J$, $k$, $A^\star$; calibration prompts, 16 images per setting and prompt
\Statex \textbf{\color{cP}Select} \Comment{means over calibration prompts}
\State $\mathcal C\gets$ single-setting grids $\cup$ tuned/base splits
\For{$\lambda\in\{0,2^{-2},2^{-1},\dots,2^{7},10^{6}\}$}
  \State $s\gets0$; \textbf{repeat} $k$ times: $s_{j^\star}\gets s_{j^\star}+1$, where $j^\star$
  \Statex \hspace{\algorithmicindent}\quad maximizes the gain in {\color{cP}$\Cov_k(s)+\lambda\,k\,A_k(s)$}
  \State $\mathcal C\gets\mathcal C\cup\{s\}$
\EndFor
\State $s^\star\gets\argmax_{s\in\mathcal C}{\color{cP}\Cov_k(s)}$ \ s.t.\ ${\color{black!70}A_k(s)\ge A^\star}$ \Comment{\cref{fig:method}(c)}
\Statex \textbf{\color{cP}Sample} \Comment{new prompt, \cref{fig:method}(d)}
\State draw $s^\star_j$ images from each setting $j$ (fresh seeds), one call each
\end{algorithmic}
\end{algorithm}

\paragraph{Menu.} Other samplers still draw dropped modes (\cref{fig:modemap}): a LoRA/weight corridor ($\alpha$~\cite{jena2025elucidating},
denoising switches~\cite{sorokin2025imagerefl,balaji2022ediffi,anil2026pgraft}), inference knobs (interval
guidance~\cite{kynkaanniemi2024interval}, CADS~\cite{sadat2024cads}, particle guidance~\cite{corso2024particle}, SDE noise,
guidance scale), and 16 rule-checked Qwen2.5-7B-Instruct \emph{prompt rewrites}~\cite{datta2023promptexpansion} (one LLM
call) filling open attributes without adding objects, numbers or spatial words. Each model receives an
\emph{architecture-adapted menu} ($|\mathcal{J}|{=}15\text{--}23$ settings): base, tuned, corridor, applicable knobs, and
rewrites at $\alpha\in\{1,0.75,0.5\}$ (weight interpolation on SDXL DPO), plus colour-free rewrites on GenEval (per-model
inventory: \cref{sec:supp-uniform}). A \emph{compact 7--8-setting menu} (base, tuned, $\alpha{\in}\{0.75,0.5\}$, PG on flow
models, plain/0.75/0.5 rewrites) matches the full menu on all 6 models (\cref{sec:exp-plane}).

\paragraph{Selection rule.} Multiplying per-setting miss factors of \cref{eq:est} estimates $\Cov_k(s)$ (exact for
single-setting grids; slightly conservative for paired-seed mixes, \cref{sec:supp-method}); $A_k(s)$ is share-weighted
accuracy. On calibration prompts, \portfolio fills $k$ slots greedily over 12 values of $\lambda\in[0,10^6]$, adds single
settings and tuned/base splits, and keeps the most varied candidate meeting $A^\star$ (and any preference-quality floor;
\cref{alg:portfolio}), within 0.06 of the $k{=}4$ exact optimum (\cref{sec:supp-proofs}).

\paragraph{Cost.} \portfolio drops into any diffusion or flow sampler with an LLM rewriter. Fitted once per model on 50--75
calibration prompts ($P/2$; 16 images/setting: 10.9--46.3 GPU-h full, 5.4--19.3 GPU-h with the compact 7--8-setting menu,
1.9--3.0$\times$ faster, or 4.3--13.4 GPU-h with 2-stage successive halving; \cref{tab:calib-eff}), sampling then costs
one call per image.

\section{Experiments}
\label{sec:exp}

\makeatletter\@ifpackageloaded{colortbl}{\providecommand{\ourrow}{\rowcolor{gray!12}}}{\providecommand{\ourrow}{}}\makeatother
\providecommand{\method}{MOSAIC}
\begin{table*}[t]
  \centering
  \scriptsize
  \setlength{\tabcolsep}{2.4pt}
  \begin{tabular}{@{}lll c cc c c c@{}}
    \toprule
    & & & accuracy & \multicolumn{2}{c}{distinct correct, $k{=}16$} & & & \\
    \cmidrule(lr){5-6}
    backbone & tuning & reward & base\,/\,tuned (\%) & base\,/\,tuned & tuned $-$ base & \shortstack{collapse\\$k$} & \shortstack{pass-loss\\$k$} & \shortstack{debt@8\\(\%)} \\
    \midrule
    FLUX.1-dev & Flow-GRPO & GenEval & 59.9 / 88.9 & 4.60 / 5.54 & \textcolor{green!50!black}{\textbf{+0.94\,$\pm$0.29}} & -- & -- & \textcolor{red!70!black}{\textbf{0.62 (14\%)}} \\
    FLUX.1-dev & Flow-GRPO & OCR & 29.1 / 78.5 & 2.92 / 6.73 & \textcolor{green!50!black}{\textbf{+3.81\,$\pm$0.30}} & -- & -- & \textcolor{green!50!black}{\textbf{$-$0.42 ($-$9\%)}} \\
    FLUX.1-dev & Flow-GRPO & PickScore & 79.8 / 85.0 & 4.72 / 3.79 & \textcolor{red!70!black}{\textbf{$-$0.93\,$\pm$0.23}} & \textbf{6} & -- & \textcolor{red!70!black}{\textbf{0.65 (17\%)}} \\
    FLUX.1-dev & Pref-GRPO (full) & UnifiedReward pairwise & 83.6 / 85.2 & 5.24 / 5.60 & \textcolor{green!50!black}{+0.36\,$\pm$0.21} & -- & -- & $-$0.11 ($-$3\%) \\
    FLUX.1-dev & SRPO / Direct-Align (full) & HPSv2.1 (SRPO) & 83.6 / 82.8 & 5.24 / 4.88 & \textcolor{red!70!black}{$-$0.36\,$\pm$0.19} & \textbf{2} & \textbf{4} & 0.15 (4\%) \\
    SD3.5-M & Flow-GRPO, KL & GenEval & 63.2 / 92.2 & 5.44 / 5.81 & \textcolor{green!50!black}{+0.37\,$\pm$0.30} & -- & -- & \textcolor{red!70!black}{\textbf{1.00 (20\%)}} \\
    SD3.5-M & Flow-GRPO, no KL & GenEval & 63.2 / 95.2 & 5.44 / 3.98 & \textcolor{red!70!black}{\textbf{$-$1.46\,$\pm$0.32}} & \textbf{9} & -- & \textcolor{red!70!black}{\textbf{1.95 (39\%)}} \\
    SD3.5-M & Flow-DPPO & GenEval2 & 11.3 / 68.2 & 1.14 / 3.04 & \textcolor{green!50!black}{\textbf{+1.90\,$\pm$0.13}} & -- & -- & \textcolor{red!70!black}{\textbf{1.66 (35\%)}} \\
    SD3.5-M & Flow-GRPO, KL & OCR & 10.1 / 43.5 & 1.28 / 3.19 & \textcolor{green!50!black}{\textbf{+1.91\,$\pm$0.19}} & -- & -- & -- \\
    SD3.5-M & Flow-GRPO, KL & PickScore & 82.1 / 85.0 & 5.39 / 4.37 & \textcolor{red!70!black}{\textbf{$-$1.03\,$\pm$0.24}} & \textbf{5} & -- & \textcolor{red!70!black}{\textbf{0.54 (13\%)}} \\
    SD3.5-M & Flow-GRPO, no KL & PickScore & 82.1 / 83.8 & 5.39 / 3.99 & \textcolor{red!70!black}{\textbf{$-$1.40\,$\pm$0.25}} & \textbf{2} & -- & \textcolor{red!70!black}{\textbf{0.82 (20\%)}} \\
    SDXL & Diffusion-DPO (full) & Pick-a-Pic pairs & 76.1 / 80.4 & 6.83 / 5.72 & \textcolor{red!70!black}{\textbf{$-$1.11\,$\pm$0.20}} & \textbf{4} & -- & \textcolor{red!70!black}{\textbf{0.79 (15\%)}} \\
    \midrule
    \multicolumn{9}{@{}l}{\emph{extra pairs, not in the 12-pair counts (same model on another prompt set, or a multi-reward model)}} \\
    FLUX.1-dev & Flow-GRPO & GenEval, GenEval300 prompts & 61.7 / 87.9 & 4.56 / 5.19 & \textcolor{green!50!black}{\textbf{+0.62\,$\pm$0.19}} & -- & -- & \textcolor{red!70!black}{\textbf{0.67 (16\%)}} \\
    SD3.5-M & DiffusionNFT & multi-reward, open prompts & 82.1 / 83.4 & 5.39 / 3.59 & \textcolor{red!70!black}{\textbf{$-$1.81\,$\pm$0.25}} & \textbf{2} & -- & \textcolor{red!70!black}{\textbf{1.02 (25\%)}} \\
    SD3.5-M & DiffusionNFT & multi-reward, GenEval prompts & 63.2 / 92.2 & 5.44 / 4.89 & \textcolor{red!70!black}{$-$0.55\,$\pm$0.33} & -- & -- & \textcolor{red!70!black}{\textbf{1.47 (30\%)}} \\
    \bottomrule
  \end{tabular}
  \caption{\textbf{Reward tuning lowers distinct correct images in 6 of 12 primary pairs at $k{\le}16$ (5 of 12 uncorrected and 4 of 12 Holm-corrected at $k{=}8$); pass@$k$ drops in 1 of 12 (0 of 12 at $k{=}8$ after Holm).} Grid of 16, 16 paired seeds, benchmark verifier. collapse\,$k$ / pass-loss\,$k$: smallest $k{\le}16$ whose uncorrected 95\% bootstrap CI of tuned $-$ base is below 0 (--: never). debt@8: ideal $-$ tuned distinct correct images at $k{=}8$ (and \% of ideal) on prompts where the base has $\ge$8 correct images (--: not estimable). $\pm$: bootstrap SE over prompts; \textbf{bold}: 95\% CI excludes 0. Extra pairs are not counted.}
  \label{tab:audit}
\end{table*}

\begin{figure}[t]
  \centering
  \includegraphics[width=\linewidth]{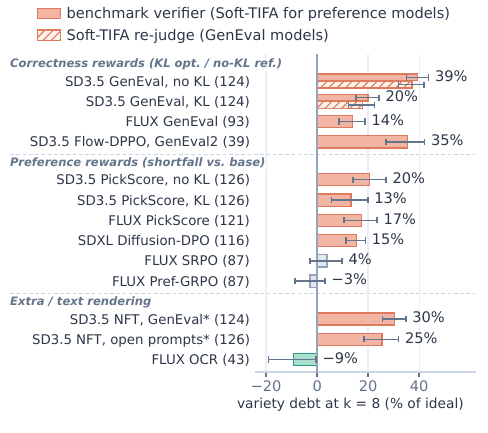}
  \caption{\textbf{Reward-tuned models owe variety, except for text rendering.} Each bar is a model's variety debt in a grid of
  eight, as a share of the ideal; longer bars mean more lost variety. Parentheses: prompts used. Hatched bars use the held-out judge,
  and $^\ast$ marks the extra pairs.}
  \label{fig:debt}
\end{figure}

\subsection{Setup}
\label{sec:exp-setup}

We audit 12 public reward-tuned models of SD3.5-M~\cite{esser2024sd3}, FLUX.1-dev and SDXL (compositional, OCR, preference
rewards) against their bases (\cref{tab:audit}) on 100--400 GenEval~\cite{ghosh2023geneval}, GenEval2, OCR or open prompts
(16 paired seeds/prompt; 64 base seeds for GenEval debt) at released settings. The benchmark verifier (GenEval object
detector, \emph{the detector}; Soft-TIFA on open prompts) scores every image. Debt and share repaid use restricted prompts;
other comparisons use all prompts unless stated. $\pm$: bootstrap SE over prompts; grids have $k{=}8$ unless stated.

\paragraph{Baselines.} We test \portfolio on six models (\cref{tab:pairs}) over the architecture-adapted menu
($|\mathcal{J}|{=}15\text{--}23$) against base, SDE noise, guidance scale, diversity samplers, lower LoRA strength, plain
rewrites, best-of-$N$, and naive base/tuned mixing (best split). Choices fit on one prompt half ($P/2{=}50\text{--}75$) and
test on the other (50 halvings) at the \emph{tuned-accuracy target} (tuned $-$ 2 pts). The \emph{strongest reference} is the
best of the target-meeting best single setting, naive mixing and plain rewrites.

\subsection{Variety debt across 12 models}
\label{sec:exp-audit}

\paragraph{Debt across models.} Every Flow-GRPO, Flow-DPPO, DiffusionNFT and Diffusion-DPO model with a compositional or
preference reward owes variety (\cref{fig:debt}), peaking at 39\% for no-KL SD3.5-M on restricted prompts; under the strict
reward (\cref{sec:tilt}), no-KL and KL still owe 37\% and 16\% (\cref{sec:supp-audit}). Online GRPO's dynamic KL decay
(\cref{sec:tilt}) helps explain why KL Flow-GRPO still loses 14--20\% variety on high-accuracy prompts. Only OCR-tuned
FLUX.1-dev has negative debt, as its base rarely renders text (\cref{tab:audit}).

\paragraph{Comparison with the base.} Direct base comparisons confound variety with accuracy. At $k{=}8$, 5 of 12 primary
pairs lose distinct correct images uncorrected (4 of 12 Holm-corrected; 6 under DINOv2 clusters), while 0 of 12 lose pass@8
after Holm; at $k{\le}16$ uncorrected, 6 lose correct variety and 1 loses pass@$k$ (\cref{tab:audit}), since one hit
suffices for pass@$k$. Conversely, the KL model beats its base via higher accuracy yet owes 20\% of the ideal---visible
only at matched accuracy. Under VQAScore, no-KL pass@4 also drops 88.5\%$\to$80.9\%.

\paragraph{Dose and response.} Debt grows with LoRA strength $\alpha$ across all three swept LoRAs (\cref{fig:dose-main}).
On no-KL, $\alpha{=}0.75$ adds 0.25 distinct correct images at equal accuracy, whereas on KL the same step costs 3.1
accuracy pts; hence \portfolio selects $\alpha$ per model.

\IfFileExists{figures/house_style_auto.tex}{
\newcommand{\houseExPrompt}{a person and a stop sign}
\newcommand{\houseExBase}{7\%}
\newcommand{\houseExNoKL}{75\%}
\newcommand{\houseExN}{25}
\newcommand{\houseNP}{27}
}{}
\begin{figure}[t]
  \centering
  \includegraphics[width=\columnwidth]{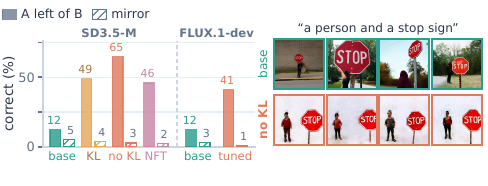}
  \caption{\textbf{Tuned models share a default layout: object A left of B.} Left: share of correct images with A, named first, left of B for SD3.5-M and FLUX.1-dev GenEval models
  (\houseNP{} two-object prompts; hatched: B left of A, the mirror). Right: SD3.5-M base and no-KL images at the same seeds, for the prompt with the median rise.}
  \label{fig:housestyle}
\end{figure}

\paragraph{A shared default layout.} Tuned models also collapse onto one layout: on two-object prompts, three separately
tuned SD3.5-M models place the first-named object on the left in 46--65\% of correct images (base: 12\%; \cref{fig:housestyle}),
though mirrored base images keep the same verdict 96.5\% of the time. FLUX.1-dev GenEval rises 12.3\%$\to$41.1\%
($c_{x,A}{<}c_{x,B}$: 61.0\%$\to$92.9\%; 300 prompts: 13.1\%$\to$36.5\%), and 150 unseen prompts (no-KL) jump
18.5\%$\to$62.8\%. Reversing prompt order (\emph{A and B}$\to$\emph{B and A}) flips $x_A{<}x_B$ by 85--93\% across all four
tuned models vs.\ 19--24\% on bases (\cref{tab:swap27}), confirming causal order-to-layout collapse (41\% of Flow-GRPO's
training prompts specify position).

\subsection{Repaying the debt of the most collapsed model}
\label{sec:exp-plane}
\label{sec:exp-when}

\begin{figure}[t]
  \centering
  \includegraphics[width=\linewidth]{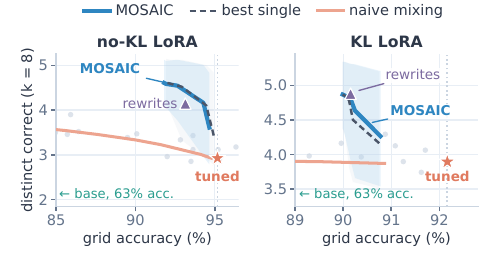}
  \caption{\textbf{On the collapsed (no-KL) model, \method\ lies far above naive mixing and at or above plain rewrites; on the KL model it selects rewrites.}
  Held-out frontiers at $k{=}8$ on 150 GenEval prompts; bands: 95\% bootstrap intervals; dashed: best single setting; dotted: the tuned model's accuracy.}
  \label{fig:pareto}
\end{figure}

\IfFileExists{figures/qual_quantile_auto.tex}{
\newcommand{\qualMAPrompt}{a photo of a horse and a computer keyboard}
\newcommand{\qualMABackbone}{SD3.5-M (no KL)}
\newcommand{\qualMARecipe}{RW@0.75}
\newcommand{\qualMATunedAcc}{8/8}
\newcommand{\qualMATunedDist}{2}
\newcommand{\qualMATunedDS}{0.15}
\newcommand{\qualMARewAcc}{8/8}
\newcommand{\qualMARewDist}{4}
\newcommand{\qualMARewDS}{0.23}
\newcommand{\qualMAMosaicAcc}{8/8}
\newcommand{\qualMAMosaicDist}{5}
\newcommand{\qualMAMosaicDS}{0.25}
\newcommand{\qualMBPrompt}{a photo of four bowls}
\newcommand{\qualMBBackbone}{SD3.5-M (no KL)}
\newcommand{\qualMBRecipe}{RW@0.75}
\newcommand{\qualMBTunedAcc}{8/8}
\newcommand{\qualMBTunedDist}{4}
\newcommand{\qualMBTunedDS}{0.07}
\newcommand{\qualMBRewAcc}{8/8}
\newcommand{\qualMBRewDist}{5}
\newcommand{\qualMBRewDS}{0.23}
\newcommand{\qualMBMosaicAcc}{8/8}
\newcommand{\qualMBMosaicDist}{7}
\newcommand{\qualMBMosaicDS}{0.25}
\newcommand{\qualMCPrompt}{a photo of four handbags}
\newcommand{\qualMCBackbone}{FLUX.1-dev}
\newcommand{\qualMCRecipe}{PG $\times$8}
\newcommand{\qualMCTunedAcc}{7/8}
\newcommand{\qualMCTunedDist}{5}
\newcommand{\qualMCTunedDS}{0.15}
\newcommand{\qualMCRewAcc}{7/8}
\newcommand{\qualMCRewDist}{5}
\newcommand{\qualMCRewDS}{0.34}
\newcommand{\qualMCMosaicAcc}{8/8}
\newcommand{\qualMCMosaicDist}{8}
\newcommand{\qualMCMosaicDS}{0.17}
}{}
\begin{figure*}[t]
  \centering
  \includegraphics[width=\textwidth]{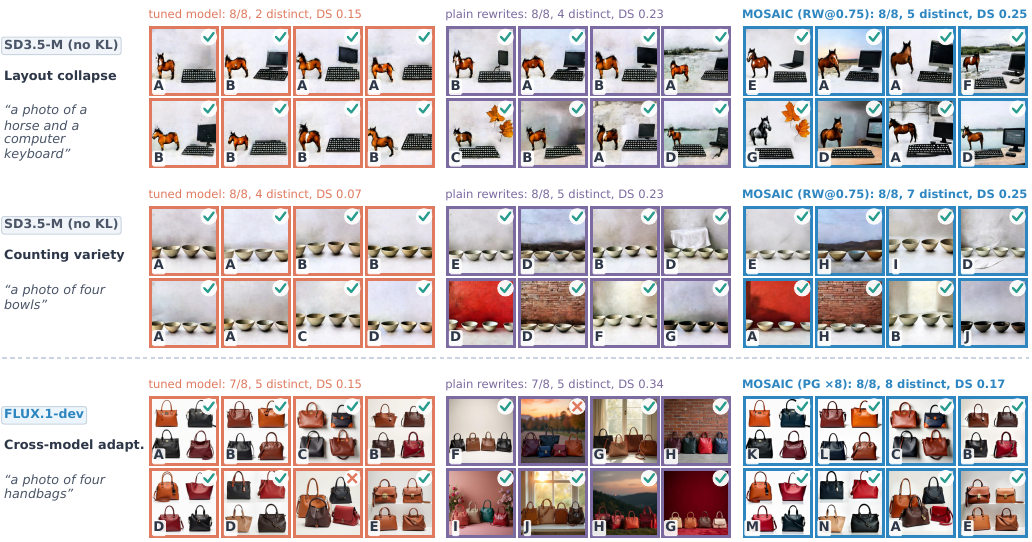}
  \caption{\textbf{\method\ breaks layout and counting collapse on SD3.5-M and adapts to particle guidance on FLUX.1-dev ($k{=}8$, 512\,px).}
  \emph{Rows~1--2} (SD3.5-M no-KL; random two-object and 75th-percentile counting prompts): \method\ (\qualMARecipe) recovers varied layouts and scenes.
  \emph{Row~3} (FLUX.1-dev GenEval; rewrites lose accuracy): \method\ switches to particle guidance (\qualMCRecipe), lifting accuracy and variety.
  Frames match headers; badges: GenEval verdicts (\checkmark/$\times$); letters: pooled distinct modes; DS: pairwise DreamSim.}
  \label{fig:qual}
\end{figure*}

\makeatletter\@ifpackageloaded{colortbl}{\providecommand{\ourrow}{\rowcolor{gray!12}}}{\providecommand{\ourrow}{}}\makeatother
\providecommand{\method}{MOSAIC}
\begin{table}[t]
  \centering
  \scriptsize
  \setlength{\tabcolsep}{1.8pt}
  \begin{tabular}{@{}l cccc@{}}
    \toprule
    & \shortstack{distinct\\correct} & \shortstack{grid\\acc.\,(\%)} & \shortstack{$\Delta$ vs.\ best\\single ref.} & \shortstack{$\Delta$ vs.\ plain\\rewrites} \\
    \midrule
    base model$^\ast$ & 3.24\,$\pm$0.22 & 63.1 & -- & -- \\
    tuned model & 2.93\,$\pm$0.14 & 95.2 & \textcolor{red!70!black}{\textbf{$-$1.49\,$\pm$0.30}} & \textcolor{red!70!black}{\textbf{$-$1.22\,$\pm$0.13}} \\
    best single setting & 4.42\,$\pm$0.35 & 93.9 & +0.00 & \textcolor{green!50!black}{+0.27\,$\pm$0.29} \\
    plain rewrites$^\ddagger$ & 4.15\,$\pm$0.19 & 93.1 & \textcolor{red!70!black}{$-$0.27\,$\pm$0.29} & -- \\
    rewrites, LoRA 0.75 & 4.48\,$\pm$0.21 & 94.5 & \textcolor{green!50!black}{+0.06\,$\pm$0.28} & \textcolor{green!50!black}{\textbf{+0.33\,$\pm$0.07}} \\
    colour-free rewrites$^\ast$ & 3.49\,$\pm$0.13 & 91.4 & \textcolor{red!70!black}{\textbf{$-$0.94\,$\pm$0.31}} & \textcolor{red!70!black}{\textbf{$-$0.66\,$\pm$0.13}} \\
    naive mixing & 2.93\,$\pm$0.14 & 95.2 & \textcolor{red!70!black}{\textbf{$-$1.49\,$\pm$0.30}} & \textcolor{red!70!black}{\textbf{$-$1.22\,$\pm$0.13}} \\
    best-of-$N$ base ($4\times$)$^\ast$ & 4.17\,$\pm$0.24 & 71.3 & -- & -- \\
    best-of-$N$ tuned ($8\times$) & 3.66\,$\pm$0.17 & 95.9 & \textcolor{red!70!black}{\textbf{$-$0.77\,$\pm$0.31}} & \textcolor{red!70!black}{\textbf{$-$0.49\,$\pm$0.14}} \\
    \ourrow \textbf{\method\ (ours)} & 4.49\,$\pm$0.27 & 93.7 & \textcolor{green!50!black}{+0.07\,$\pm$0.16} & \textcolor{green!50!black}{+0.34\,$\pm$0.19} \\
    \bottomrule
  \end{tabular}
  \caption{\textbf{At the tuned accuracy, \method\ matches the best single setting ($+$0.07\,$\pm$0.16) and significantly beats plain rewrites on restricted prompts ($+$0.53\,$\pm$0.10) and Soft-TIFA ($+$0.54\,$\pm$0.10).} SD3.5-M GenEval no-KL, $k{=}8$, held-out means $\pm$ bootstrap SE (paired for $\Delta$; \textbf{bold}: 95\% CI excludes 0; all-150 $\Delta$ vs.\ rewrites crosses 0). Compute: $1\times$ except best-of-$N$ ($4\times$ base, $8\times$ tuned). $^\ddagger$Meets target on 66\% of halves (LoRA~0.75: 94\%); $^\ast$misses it.}
  \label{tab:ablation}
  \label{tab:frontier}
\end{table}

\paragraph{Simple fixes.} On SD3.5-M no-KL (\cref{tab:ablation}), base, base best-of-$N$, CADS and switching miss the
target; SDE noise, guidance, LoRA~0.75 and particle guidance meet it but trail \portfolio by 1.3--1.6. On all 150 prompts,
APG ($w{=}4.5$)~\cite{sadat2025apg} and OSCAR~\cite{wu2025oscar} also fail (no-KL: 3.01 / 2.94 vs.\ 2.93 tuned, $-1.9$ /
$-7.8$\,pt acc.; KL APG: 4.06 vs.\ 3.89, $-0.85$ vs.\ rewrites; \cref{tab:apg-oscar}). Plain rewrites are the strongest
single fix, meeting the target in 66\% of halves.

\makeatletter\@ifpackageloaded{colortbl}{\providecommand{\ourrow}{\rowcolor{gray!12}}}{\providecommand{\ourrow}{}}\makeatother
\providecommand{\method}{MOSAIC}
\makeatletter\@ifpackageloaded{colortbl}{\providecommand{\ourcell}{\cellcolor{gray!12}}}{\providecommand{\ourcell}{}}\makeatother
\begin{table}[t]
  \centering
  \footnotesize
  \setlength{\tabcolsep}{3pt}
  \begin{tabular}{@{}l ccc@{}}
    \toprule
    & \multicolumn{3}{c}{prompt rewrites} \\
    \cmidrule(l){2-4}
    GenEval category & plain & LoRA 0.75$^\star$ & colour-free \\
    \midrule
    counting & \textcolor{red!70!black}{\textbf{$-$4.3\,$\pm$2.1}} & \ourcell \textcolor{green!50!black}{+2.4\,$\pm$1.9} & \textcolor{red!70!black}{\textbf{$-$3.6\,$\pm$1.8}} \\
    position & \textcolor{red!70!black}{\textbf{$-$3.2\,$\pm$1.3}} & \ourcell \textcolor{red!70!black}{$-$3.9\,$\pm$2.5} & \textcolor{red!70!black}{$-$1.6\,$\pm$1.4} \\
    two objects & \textcolor{green!50!black}{+0.2\,$\pm$1.7} & \ourcell \textcolor{green!50!black}{+2.5\,$\pm$1.4} & \textcolor{red!70!black}{\textbf{$-$6.9\,$\pm$2.6}} \\
    all categories & \textcolor{red!70!black}{\textbf{$-$1.9\,$\pm$0.6}} & \ourcell \textcolor{red!70!black}{$-$0.7\,$\pm$0.8} & \textcolor{red!70!black}{\textbf{$-$3.6\,$\pm$0.8}} \\
    all, held-out judge$^\dagger$ & \textcolor{red!70!black}{$-$0.7\,$\pm$0.7} & \ourcell \textcolor{green!50!black}{+1.1\,$\pm$1.1} & \textcolor{red!70!black}{$-$1.2\,$\pm$0.8} \\
    \bottomrule
  \end{tabular}
  \caption{\textbf{Plain rewrites lose counting ($-$4.3) and position ($-$3.2) accuracy; LoRA 0.75 restores counting and overall (position CI crosses 0).} $\Delta$ vs.\ tuned (pts), no-KL GenEval. $\pm$: SE; \textbf{bold}: 95\% CI excludes 0. $^\star$\method. $^\dagger$Soft-TIFA.}
  \label{tab:rewrite-fail}
\end{table}

\paragraph{Accuracy of rewrites.} Plain rewrites significantly lose accuracy on counting ($-4.3{\pm}2.1$), position
($-3.2{\pm}1.3$) and overall ($-1.9{\pm}0.6$; \cref{tab:rewrite-fail}), driven by setting suffixes ($-7.7$ counting, $-5.1$
position pts; \cref{sec:supp-rewrites}). Lowering LoRA to 0.75 recovers counting ($+2.4{\pm}1.9$) and overall
($-0.7{\pm}0.8$), while position stays noisy ($-3.9{\pm}2.5$, 95\% CI crosses 0), and distinct correct images jump $+1.55$
over tuned.

\paragraph{\portfolio's choice.} \portfolio picks rewrites@0.75 in 33/50 halvings, drawing 4.49 vs.\ 2.93 tuned
(\cref{tab:ablation,fig:pareto}). On all 150 prompts it matches the best single setting ($+0.07{\pm}0.16$) and leads plain
rewrites by $+0.34{\pm}0.19$ (both CIs cross 0), while significantly beating plain rewrites on restricted prompts
($+0.53{\pm}0.10$) and Soft-TIFA ($+0.54{\pm}0.10$; \cref{tab:final-supp}). Qualitatively (\cref{fig:qual}), \portfolio
breaks layout and counting collapse on SD3.5-M no-KL (horse+keyboard 2$\to$5, four bowls 4$\to$7) and switches to particle
guidance on FLUX.1-dev GenEval (four handbags: PG~$\times$8, 5$\to$8 distinct at 8/8 accuracy).

\paragraph{Debt repaid and base-support mode recall.} On restricted prompts, \portfolio repays 93\% of total debt vs.\ 66\%
for plain rewrites and 0\% for naive mixing (\cref{tab:debt-repaid}), beating plain rewrites on 69\% of prompts (counting
$+0.66$, position $+0.60$). Restricting modes to the 64-seed base support separates base-mode recovery from extrinsic
rewrite novelty: on no-KL, 91\% of plain rewrites' \texttt{main} gain is extrinsic (3.2\% base-support debt repaid, TV
0.858$\to$0.853), whereas \portfolio repays 19.9\% (6.2$\times$; TV 0.739) on \texttt{main} and 34.3\% (80\% of its layout
gain; TV 0.750$\to$0.593) on \texttt{layout}. On KL, plain rewrites ($-6.5\%$) and \portfolio (selecting them under unconstrained $\Cov_8$: $-4.8\%$, TV $0.630{\to}0.703$)
lose base modes, while LoRA-blended rewrites (\texttt{@0.5}) recover $+7.1\%$ (\texttt{main}) / $+39.2\%$ (\texttt{layout}).

\begin{figure}[t]
  \centering
  \includegraphics[width=\columnwidth]{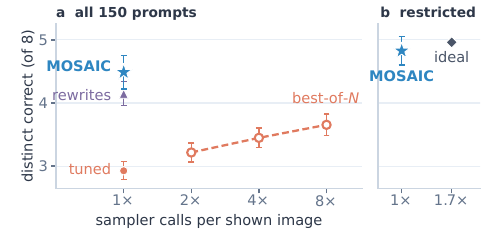}
  \caption{\textbf{\method\ at 1$\times$ beats best-of-$N$ at 8$\times$ and gets 97\% of the ideal at 59\% of rejection sampling's calls.}
  No-KL GenEval LoRA, $k{=}8$, tuned-accuracy target, held-out. (a) All 150 prompts; (b) 124 restricted prompts, ideal:
  rejection sampling of the base. Bars: $\pm$1 SE.}
  \label{fig:price}
\end{figure}

\paragraph{Price of variety and compact menu.} Tuned best-of-$N$ draws 3.66 at 8$\times$ (\cref{fig:price}); KL
needs 8$\times$ to match \portfolio at 1$\times$, and \portfolio reaches 97\% of ideal at 59\% of rejection calls
(novelty filter: 4.77 no-KL / 5.55 KL at 2$\times$; 30.7\,s/grid incl.\ 1.1\,s LLM vs.\ 59.2\,s Bo16, 236.7\,s
Bo64). A compact 7--8-setting menu (base, tuned, $\alpha{\in}\{0.75,0.5\}$, PG [flow], rewrites) matches the
exact modal choice on 6/6 models within $\pm$0.02 $\Cov_8$, cutting calibration 1.9--3.0$\times$ (5.4--19.3 vs.\
10.9--46.3 GPU-h; 2-stage: 4.3--13.4; \cref{tab:calib-eff}).

\subsection{\portfolio on other models}
\label{sec:exp-pairs}

\providecommand{\method}{MOSAIC}
\makeatletter\@ifpackageloaded{colortbl}{\providecommand{\ourcell}{\cellcolor{gray!12}}}{\providecommand{\ourcell}{}}\makeatother
\begin{table}[t]
  \centering
  \scriptsize
  \setlength{\tabcolsep}{1.5pt}
  \begin{tabular}{@{}l l c c c c@{}}
    \toprule
    reward-tuned model & modal choice & tuned & \ourcell\textbf{\shortstack{\method\\(acc.\,\%)}} & gain & \shortstack{$\Delta$ vs.\ best\\ref.} \\
    \midrule
    SD3.5 GenEval, no KL & rewr.\,@0.75 $\times$8 & 2.93 & \ourcell 4.49/93.7 & \textcolor{green!50!black}{+53\%} & \textcolor{green!50!black}{+0.07\,$\pm$0.16} \\
    SD3.5 GenEval, KL & plain rewr.\ $\times$8 & 3.87 & \ourcell 4.79/90.3 & \textcolor{green!50!black}{+24\%} & \textcolor{green!50!black}{+0.15\,$\pm$0.17} \\
    FLUX GenEval & PG $\times$8 & 3.61 & \ourcell 4.11/86.8 & \textcolor{green!50!black}{+14\%} & \textcolor{green!50!black}{+0.21\,$\pm$0.19} \\
    FLUX PickScore & rewr.\,@0.75 $\times$8 & 2.97 & \ourcell 5.21/85.4 & \textcolor{green!50!black}{+76\%} & \textcolor{green!50!black}{+0.31\,$\pm$0.45} \\
    SD3.5 PickScore, KL & 5 base, 3 tuned & 3.11 & \ourcell 4.50/84.5 & \textcolor{green!50!black}{+45\%} & \textcolor{green!50!black}{+0.42\,$\pm$0.40} \\
    SDXL DPO & 6 tuned, 2 base & 3.92 & \ourcell 4.26/79.7 & \textcolor{green!50!black}{+9\%} & \textcolor{green!50!black}{+0.02\,$\pm$0.15} \\
    \bottomrule
  \end{tabular}
  \caption{\textbf{Under an architecture-adapted menu ($|\mathcal{J}|{=}15\text{--}23$), \method\ selects a single setting on 4 of 6 models and mixes tuned and base models on 2 of 6.} $k{=}8$, accuracy-only target, held-out means. Modal choice: most frequent grid over 50 halvings (rewr.: rewrites; @0.75: LoRA~0.75; PG: particle guidance). Gain: \method\ over tuned. $\Delta$: \method\ minus strongest 1$\times$ reference (best single or naive mix; $\pm$: bootstrap SE; 0/6 CIs exclude 0 on accuracy-only targets; joint quality constraints in \cref{sec:exp-pairs}).}
  \label{tab:pairs}
  \label{tab:choice}
\end{table}

\paragraph{No fixed recipe.} Over the architecture-adapted menu ($|\mathcal{J}|{=}15\text{--}23$, \cref{tab:pairs}), four
models pick a single setting---rewrites@0.75 on SD3.5-M no-KL ($+53\%$) and FLUX PickScore ($+76\%$), plain rewrites on
SD3.5-M KL ($+24\%$, 99\% debt repaid), PG on FLUX GenEval ($+14\%$)---while two accurate-base preference models mix tuned
and base: SD3.5-M PickScore (3T$+$5B, $+45\%$) and SDXL DPO (6T$+$2B, $+9\%$). On accuracy-only targets, \portfolio matches
the oracle reference ($+0.02$ to $+0.42$; 0/6 CIs exclude 0). Held-out target meeting at zero margin is 46--74\% (plain
rewrites: 0--60\%); a $+1.0$\,pt margin lifts feasibility to 76--90\% (SDXL 46\%$\to$88\%; joint quality $+1.0$\,pt/$+0.05$
lifts FLUX 52\%$\to$100\% at 4.18, SD3.5-M 62\%$\to$80\%, SDXL 64\%$\to$90\%, \cref{tab:margin-sweep}b). Disjoint seeds ($j{=}16\text{--}23$) confirm our product estimator is conservative ($+0.23$
SD3.5-M, $+0.04$ SDXL; \cref{sec:supp-uniform}). Recipes transfer: unseen GenEval draws 4.13 (tuned 2.69, refit
4.12); zero-shot on 100 open prompts, frozen rewrites@0.75 lifts Soft-TIFA 69.1$\to$76.0\% and $\Cov_8$ 2.61$\to$4.99
($+2.37{\pm}0.17$ vs.\ tuned, $+1.08$ vs.\ rewrites; \cref{sec:supp-transfer}).

\paragraph{Quality-constrained mixing beats every single setting.} Soft-TIFA-only \portfolio drops PickScore
$0.57{\pm}0.12$ (SD3.5-M), $0.58{\pm}0.12$ (FLUX) and HPSv2.1 $0.43{\pm}0.23$ (SDXL DPO), 31--53\% of the tuned$-$base gap.
Enforcing ${\ge}75\%$ preference-gain retention disqualifies every single rewrite setting, so \portfolio's mixes
significantly beat the best feasible single setting (\cref{tab:quality-supp}): FLUX PickScore (4T$+$4 RW@0.75) hits 4.42
vs.\ 3.16 ($+1.25{\pm}0.21$ $[+0.79,+1.60]$; $+0.45{\pm}0.12$ at ${\ge}90\%$; $+1.45{\pm}0.18$ vs.\ tuned); SDXL DPO
(6T$+$2B) hits 4.23 vs.\ 3.97 under PickScore ($+0.26{\pm}0.12$ $[+0.002,+0.46]$; $+0.31{\pm}0.11$ vs.\ tuned) and 4.24 vs.\
3.95 under HPSv2.1 ($+0.29{\pm}0.13$ $[+0.04,+0.56]$; $+0.32{\pm}0.11$ vs.\ tuned); SD3.5-M PickScore gains $+0.47{\pm}0.29$
at ${\ge}75\%$ (6T$+$2 RW@0.5; $+1.06{\pm}0.29$ vs.\ tuned) and $+0.75{\pm}0.36$ $[+0.06,+1.52]$ at ${\ge}50\%$ (3T$+$5 sw~0.4).

\subsection{Robustness of the measurement}
\label{sec:exp-metric}

\paragraph{Judge.} Because Flow-GRPO optimizes the GenEval detector directly, we rule out verifier overfitting using
held-out Soft-TIFA (Qwen3-VL-8B) and validate both against blind cross-family VLM labels ($n{=}50$;
\cref{sec:supp-measure}): Soft-TIFA agrees on 92\% vs.\ 84\% for the detector ($\kappa$ 0.62 vs.\ 0.24; 94\% / 0.73 on
full-pool verdicts) while preserving both the variety-debt ordering (\cref{fig:debt}) and \portfolio's lead over plain
rewrites ($+0.54{\pm}0.10$, \cref{tab:final-supp}).

\paragraph{Definition of ``distinct'' and base-only IIA.} On KL, layout$\times$colour counts $+0.64$ over base at $k{=}8$,
whereas DINOv2/DreamSim count fewer. Across six definitions, \portfolio leads plain rewrites by $+0.14\text{--}0.43$ at
target (main: $+0.34{\pm}0.19$ $[-0.24,+0.59]$; unconstrained: $+0.28\text{--}0.59$, all sig.) within 0.01 of best single.
Without colour ($P{=}124$), no-KL debt/repaid is: layout 42\%/61\%, DINOv2 60\%/87\%, DreamSim 64\%/73\% ($P{=}99$),
Soft-TIFA 65--101\% (KL: layout 28\%/59\%, DINOv2 35\%/98\%, DreamSim debt 44\%, $P{=}99$; \cref{tab:colourfree-debt}).
Under a fixed base-only DINOv2 codebook (IIA, \cref{tab:iia-codebook}), plain rewrites recover zero base modes
on no-KL (0.64 vs.\ 0.65 tuned), while \portfolio hits 1.14 (\texttt{main-sel}; open-set 2.99 vs.\ 2.74) and
1.30 (\texttt{cb-sel}, $+0.65{\pm}0.06$; open-set 3.11).

\section{Conclusion}
\label{sec:conclusion}

Reward-tuned text-to-image models lose substantial correct variety across backbones and objectives (14--20\%
objective-unrequired debt under KL; up to 39\% without KL). Accuracy and pass@$k$ hide this loss, while SD3.5-M and
FLUX.1-dev converge on one causal left-to-right layout. Yet lost base modes remain reachable at test time, with no single
fix working everywhere. \portfolio calibrates grid shares once per model over an architecture-adapted (or compact
7--8-setting) menu at 1$\times$ compute---selecting rewrites, particle guidance, or mixes---matching the oracle reference
on accuracy-only targets, transferring to unseen and open prompts, and beating every feasible single setting via mixes
under preference retention. Audit correct variety at matched accuracy alongside pass@$k$, and calibrate the sampler before
retraining weights.

\paragraph{Limitations.} Zero-debt optimality holds for flat correctness under marginal KL, whereas preference rewards
sharpen high-scoring modes. Calibration uses a one-time verifier pass over 50--75 prompts with frozen weights; human
evaluation and broader OOD transfer remain future work.

\clearpage
\section*{LLM Usage Statement}
We used the Claude Code agent (Anthropic) to write and debug most of the code. We also used it to
launch and monitor experiments. The authors defined the
research direction, checked the code, the results and every claim against the logged runs, and take full responsibility for
the content.

{
  \small
  \bibliographystyle{ieeenat_fullname}
  \bibliography{refs,writer,related}
}

\clearpage
\appendix
\setcounter{table}{0}\renewcommand{\thetable}{S\arabic{table}}\renewcommand{\theHtable}{S\arabic{table}}
\setcounter{figure}{0}\renewcommand{\thefigure}{S\arabic{figure}}\renewcommand{\theHfigure}{S\arabic{figure}}
\setcounter{algorithm}{0}\renewcommand{\thealgorithm}{S\arabic{algorithm}}
\setcounter{equation}{0}\renewcommand{\theequation}{S\arabic{equation}}\renewcommand{\theHequation}{S\arabic{equation}}
\renewcommand{\topfraction}{0.9}
\renewcommand{\dbltopfraction}{0.9}
\renewcommand{\bottomfraction}{0.6}
\renewcommand{\textfraction}{0.07}
\renewcommand{\floatpagefraction}{0.6}
\renewcommand{\dblfloatpagefraction}{0.6}
\setcounter{topnumber}{3}
\setcounter{bottomnumber}{2}
\setcounter{dbltopnumber}{3}
\setcounter{totalnumber}{5}

\twocolumn[{%
  \centering
  \Large\textbf{Appendix}\\[0.5em]
  \vspace{0.5em}
}]


\noindent This appendix gives \portfolio's method, measurement, and calibration details (\cref{sec:supp-method}), additional
experimental results (\cref{sec:supp-results}), extended qualitative galleries across preference and compositional backbones
(\cref{sec:gallery}), and complete theoretical proofs (\cref{sec:supp-theory}).

\section{Method, Measurement, and Calibration}
\label{sec:supp-method}

\paragraph{Menu and protocol.} Every setting in our menu costs one network evaluation per denoising step. The 19 core settings
comprise: (i)~tuned LoRA strengths $\alpha\in\{0.25,0.5,0.75,1,1.25\}$; (ii)~the base model plus forward (base$\to$LoRA) and
reverse (LoRA$\to$base) denoising-step switches at $\tau\in\{0.2,0.4,0.6\}$; and (iii)~inference knobs on the tuned model:
interval guidance (middle 20--80\% of steps), CADS ($\sigma{=}0.1$), particle guidance ($0.02, 0.05$), SDE noise
($\eta{=}0.8$), and guidance scales $3$ and $7$. Adding prompt rewrites (16 per prompt from one LLM call) at full strength,
$\alpha{=}0.75$, $\alpha{=}0.5$, and colour-free rewrites yields $|\mathcal{J}|{=}23$ settings on both SD3.5-M GenEval models.
The other four models use a streamlined architecture-adapted menu dropping redundant corridor entries ($\alpha{=}1.25$, forward
$\tau{=}0.6$, reverse $\tau{\in}\{0.4,0.6\}$, PG~$0.02$) and non-applicable knobs: FLUX.1-dev omits interval guidance
(guidance-distilled) and adds CADS~$0.03,0.05$ ($|\mathcal{J}|{=}19$ GenEval, $18$ PickScore); SD3.5-M PickScore omits
colour-free rewrites ($|\mathcal{J}|{=}17$); and fully fine-tuned SDXL Diffusion-DPO (where $\alpha$ interpolates UNet
weights) omits flow-matching-only PG, $\eta{=}0.8$, and colour-free rewrites ($|\mathcal{J}|{=}15$; \cref{tab:calib-eff}a).

Unless noted otherwise, evaluations use $k{=}8$, 16 paired seeds per prompt, and 50 random 50/50 prompt halvings
($P_{\mathrm{sel}}{=}75$ on GenEval, $50$ on 100-prompt preference sets). The \emph{tuned-accuracy target} enforces grid
accuracy $\ge$ tuned $-$ 2\,pt on the selection half; $\pm$ denotes paired prompt bootstrap SE re-fitting the optimizer in
every resample. Algorithm~\ref{alg:portfolio} sweeps $\lambda\in\{0,0.25,0.5,1,2,\dots,128,10^6\}$ (plus a 2-D
$(\lambda_a,\lambda_q)$ grid under joint preference constraints), pools the greedy trajectories with all single settings and
base/tuned splits, and selects the highest-variety feasible candidate. Because mixed-grid variety is estimated via the
marginal-product estimator over locked seeds ($j{=}0\text{--}15$), \cref{tab:indep-val} validates it on fresh disjoint seeds
($j{=}16\text{--}23$). \Cref{tab:calib-eff} details full calibration GPU-hours, per-grid latency, 2-stage successive halving
(1.9--6.3$\times$ faster), and the compact 7--8-setting menu (\texttt{compact8}), which matches the exact modal choice on 6/6
models within $\pm 0.02\,\Cov_8$ at 1.9--3.0$\times$ lower calibration cost.

\makeatletter\@ifpackageloaded{colortbl}{\providecommand{\ourrow}{\rowcolor{gray!12}}}{\providecommand{\ourrow}{}}\makeatother
\providecommand{\method}{MOSAIC}
\begin{table*}[t]
  \centering
  \scriptsize
  \setlength{\tabcolsep}{2.4pt}
  \textbf{(a) Full calibration cost ($P_{\mathrm{sel}}{\times}16$; $P_{\mathrm{sel}}{=}75$ GenEval, $50$ preference) and test-time $k{=}8$ grid latency (s/prompt, 1$\times$ A40)}\par\vspace{2pt}
  \begin{tabular}{@{}l cc cc ccccc@{}}
    \toprule
    model & $|\mathcal J|$ & $P_{\mathrm{sel}}$ & \shortstack{calib.\\images} & \shortstack{calib.\\GPU-h} & \shortstack{\method\\1$\times$ (s)} & \shortstack{Bo16\\2$\times$ (s)} & \shortstack{Bo64\\8$\times$ (s)} & \shortstack{RejSamp\\1.7$\times$ (s)} & \shortstack{RW+Nov\\2$\times$ (s)} \\
    \midrule
    SD3.5-M GenEval, no KL & 23 & 75 & 27,600 & 27.1 & 29.6 (30.7) & 59.2 & 236.7 & 50.3 & 60.2 \\
    SD3.5-M GenEval, KL & 23 & 75 & 27,600 & 27.2 & 29.6 (30.7) & 59.2 & 236.8 & 50.3 & 60.3 \\
    FLUX.1-dev GenEval & 19 & 75 & 22,800 & 46.3 & 55.3 (56.4) & 110.7 & 442.7 & 94.1 & 111.8 \\
    FLUX.1-dev PickScore & 18 & 50 & 14,400 & 28.9 & 26.1 (27.1) & 52.1 & 208.5 & 44.3 & 53.2 \\
    SD3.5-M PickScore, KL & 17 & 50 & 13,600 & 10.9 & 22.4 (23.5) & 44.8 & 179.3 & 38.1 & 45.9 \\
    SDXL Diffusion-DPO & 15 & 50 & 12,000 & 18.2 & 42.1 (43.1) & 84.1 & 336.4 & 71.5 & 85.2 \\
    \bottomrule
  \end{tabular}
  \par\vspace{5pt}\textbf{(b) Two-stage successive halving vs.\ full calibration ($k{=}8$, tuned-accuracy target)}\par\vspace{2pt}
  \begin{tabular}{@{}l l cc c c c c@{}}
    \toprule
    model & budget & \shortstack{calib.\\images} & \shortstack{GPU-h} & speedup & $\Cov_8$ & $\Delta$ vs.\ full & \shortstack{modal\\agree (\%)} \\
    \midrule
    SD3.5-M GenEval, no KL & full ($75{\times}16$) & 27,600 & 27.1 & 1.0$\times$ & 4.49 & -- & 100\% \\
    & 2-stage A & 10,000 & 9.8 & 2.8$\times$ & 4.48 & \textcolor{red!70!black}{$-$0.01} & 64\% \\
    & 2-stage B & 4,400 & 4.3 & 6.3$\times$ & 4.47 & \textcolor{red!70!black}{$-$0.02} & 48\% \\
    \midrule
    SD3.5-M GenEval, KL & full ($75{\times}16$) & 27,600 & 27.2 & 1.0$\times$ & 4.79 & -- & 100\% \\
    & 2-stage A & 10,000 & 9.8 & 2.8$\times$ & 4.73 & \textcolor{red!70!black}{$-$0.05} & 60\% \\
    & 2-stage B & 4,400 & 4.3 & 6.3$\times$ & 4.65 & \textcolor{red!70!black}{$-$0.14} & 42\% \\
    \midrule
    FLUX.1-dev PickScore & full ($50{\times}16$) & 14,400 & 28.9 & 1.0$\times$ & 5.21 & -- & 100\% \\
    & 2-stage A & 6,700 & 13.4 & 2.1$\times$ & 5.06 & \textcolor{red!70!black}{$-$0.15} & 28\% \\
    & 2-stage B & 3,900 & 7.8 & 3.7$\times$ & 5.02 & \textcolor{red!70!black}{$-$0.20} & 32\% \\
    \midrule
    SDXL Diffusion-DPO & full ($50{\times}16$) & 12,000 & 18.2 & 1.0$\times$ & 4.27 & -- & 100\% \\
    & 2-stage A & 6,400 & 9.7 & 1.9$\times$ & 4.27 & +0.00 & 50\% \\
    & 2-stage B & 3,600 & 5.5 & 3.3$\times$ & 4.34 & \textcolor{green!50!black}{+0.07} & 16\% \\
    \bottomrule
  \end{tabular}
  \par\vspace{5pt}\textbf{(c) Compact 7--8-setting menu (\texttt{compact8}) vs.\ full menu (all 6 models, $k{=}8$, tuned-accuracy target)}\par\vspace{2pt}
  \begin{tabular}{@{}l cc c cc c l@{}}
    \toprule
    model & \shortstack{full\\$|\mathcal J|$ / GPU-h} & \shortstack{\texttt{compact8}\\$|\mathcal J|$ / GPU-h} & speedup & \shortstack{full\\$\Cov_8$} & \shortstack{\texttt{compact8}\\$\Cov_8$} & \shortstack{$\Delta(\text{c8}-\text{full})$\\$\pm$ SE} & \shortstack{modal match\\(shared choice)} \\
    \midrule
    SD3.5-M GenEval, no KL & 23 / 27.1 & 8 / 9.2 & 2.9$\times$ & 4.49 & 4.49 & +0.00\,$\pm$0.05 & Yes (rewr.\,@0.75 $\times$8) \\
    SD3.5-M GenEval, KL & 23 / 27.2 & 8 / 9.0 & 3.0$\times$ & 4.79 & 4.78 & $-$0.01\,$\pm$0.10 & Yes (rewr. $\times$8) \\
    FLUX.1-dev GenEval & 19 / 46.3 & 8 / 19.3 & 2.4$\times$ & 4.11 & 4.10 & $-$0.01\,$\pm$0.10 & Yes (PG $\times$8) \\
    FLUX.1-dev PickScore & 18 / 28.9 & 8 / 11.7 & 2.5$\times$ & 5.21 & 5.23 & +0.01\,$\pm$0.14 & Yes (rewr.\,@0.75 $\times$8) \\
    SD3.5-M PickScore, KL & 17 / 10.9 & 8 / 5.4 & 2.0$\times$ & 4.50 & 4.48 & $-$0.02\,$\pm$0.27 & Yes (3 tuned + 5 base) \\
    SDXL Diffusion-DPO & 15 / 18.2 & 7 / 9.6 & 1.9$\times$ & 4.27 & 4.29 & +0.02\,$\pm$0.12 & Yes (6 tuned + 2 base) \\
    \bottomrule
  \end{tabular}
  \caption{\textbf{Test-time \method\ matches 1$\times$ tuned generation (plus $\sim$1.1\,s/prompt for rewriting), 2-stage successive halving cuts calibration cost by 1.9--6.3$\times$, and the compact 7--8-setting menu (\texttt{compact8}) matches the exact modal choice on 6/6 models within $\pm$0.02 $\Cov_8$ at 1.9--3.0$\times$ lower cost.} (a) Measured on A40-class GPUs; $|\mathcal J|\in\{23,23,19,18,17,15\}$ reflects architecture- and benchmark-applicable menu entries (\cref{sec:supp-method}) evaluated on $P_{\mathrm{sel}}{=}75$ (GenEval) or $50$ (preference) calibration prompts $\times 16$ seeds; \method\ column shows without (with) 1$\times$ LLM rewrite call. Bo16 / Bo64: best-of-16 / 64; RejSamp: 1.7$\times$ rejection sampling; RW+Nov: rewrites + novelty ($2\times$, incl.\ LLM). (b) Two-stage A / B progressively prune settings across seeds/prompts. (c) \texttt{compact8} keeps \{base, tuned, $\alpha{\in}\{0.75,0.5\}$, PG $0.05$ [flow models only], plain/0.75/0.5 rewrites\}; all 95\% CIs of $\Delta(\text{c8}{-}\text{full})$ cover 0 (SDXL full-menu $4.267{\to}4.27$ vs.\ $4.264{\to}4.26$ in main Tab.~\ref{tab:pairs} reflects the 2-D pair-pool rounding boundary).}
  \label{tab:calib-eff}
  \label{tab:calib-cost}
\end{table*}

\subsection{Operational Measurement Specification}
\label{sec:supp-measure}

\paragraph{Prompts and verifiers.} We evaluate on 150 GenEval prompts, the 150 longest Flow-GRPO OCR prompts, and 150 open
prompts from PartiPrompts, DrawBench, and GenEval~2 with Soft-TIFA atoms. Verifiers are the GenEval object detector, OCR exact
match (normalised target substring in normalised PaddleOCR output), Soft-TIFA and VQAScore using
\texttt{Qwen/Qwen3-VL-8B-Instruct} (\texttt{bfloat16}, single forward pass over first-token logits), and BLIP-2 VQAScore. For
\emph{Soft-TIFA}, each atom appends ``Answer in one word.''; per-atom probability sums over accepted token spellings
(\texttt{Yes/yes} with/without leading space, plus digits for counting), and an image is correct iff \emph{every atom
$P{>}0.5$}. For \emph{VQAScore}, correctness is $P(\text{Yes})\ge 0.7$. Modes partition \emph{correct images only}.

\paragraph{Structured mode definitions.}
\emph{GenEval:} let $a,b$ be the top-scoring boxes of the first two named classes. For $\ge 2$ classes, layout combines
GenEval's \texttt{relative\_position} rule (\texttt{POSITION\_THRESHOLD}${=}0.1$) with the area-ratio bin
$\mathrm{area}(a)/\mathrm{area}(b)\in\{<0.5,\,0.5\text{--}2,\,>2\}$; for one class, it combines its $3{\times}3$ box-centre
cell with $\mathrm{area}(a)/(WH)\in\{<0.1,\,0.1\text{--}0.35,\,>0.35\}$. For classes without prompt-specified colour, we append
the top-box CLIP 10-colour label (threshold $0.3$).
\emph{OCR:} combines union-box $3{\times}3$ position, letter-case pattern (\texttt{upper/lower/title/mixed/none}), and a
DINOv2 style cluster ($\tau_{\mathrm{ocr}}{=}0.26$).
\emph{Open-prompt VLM attributes:} Qwen3-VL-8B-Instruct first-token softmax argmax over five closed-set questions yielding
$(\text{style}[4],\,\text{setting}[3],\,\text{framing}[3],\,\text{light}[4][,\,\text{colour}[11]])$ (colour included only
when open).

\paragraph{Perceptual clusters and cross-VLM judge check.} DINOv2 (\texttt{facebook/dinov2-base} L2-normalised CLS) and
DreamSim clusters use agglomerative average-linkage cosine clustering calibrated once on 50 pilot prompts ($n{=}32$ SD3.5-M
base images, target $8.0$ clusters): GenEval $\tau{=}0.34$ (DINOv2) and $\tau{=}0.37$ (DreamSim). Because pooled clustering
depends on the comparison pool, structured modes remain primary and \cref{tab:iia-codebook} confirms perceptual conclusions
under a strictly menu-independent base-only codebook (IIA). On 50 stratified random GenEval images labelled blind by an
independent cross-family VLM agent (Anthropic Claude; automated sanity check, not human annotators), Soft-TIFA agrees on 92\%
vs.\ 84\% for the GenEval detector ($\kappa{=}0.62$ vs.\ $0.24$; 94\% / $\kappa{=}0.73$ on full-pool verdicts).

\paragraph{LLM prompt rewriter.} All rewrites append a continuation after a comma (``$\langle$prompt$\rangle$,
$\langle$suffix$\rangle$'') using \texttt{Qwen2.5-7B-Instruct} (\texttt{temperature}${=}0.9$, \texttt{top\_p}${=}0.95$) to
collect $n{=}16$ unique valid suffixes per prompt. \texttt{validate\_suffix} rejects empty suffixes, $>25$ words, digits,
unmentioned COCO classes, populated-scene/extra-object words, and number/spatial/negation words (plus all colour words when the
prompt specifies colour). Standard GenEval rewrites (\texttt{v1}) vary setting, lighting/style, and open colours; open-prompt
rewrites (\texttt{v2}) dynamically block words from closed prompt dimensions; colour-free rewrites (\texttt{v3}) forbid all
colour words on every prompt.

\section{Additional Experimental Results}
\label{sec:supp-results}

\subsection{Audit, Strict Reward, and Dose--Response}
\label{sec:supp-audit}
With Holm correction across all 12 primary pairs, 4 models (all preference-tuned) lose distinct correct images vs.\ their base
under the main definition (6 under DINOv2), while 0/12 lose pass@8 (uncorrected, only FLUX.1-dev SRPO drops pass@4: $0.915$
vs.\ $0.936$; under VQAScore, SD3.5-M GenEval no-KL drops pass@4 $88.5\%{\to}80.9\%$). Under the strict GenEval reward
(exact counts, no extra objects, where Assumption~A1 holds exactly), SD3.5-M no-KL and KL still owe $1.64$ (37\%) and $0.72$
(16\%) distinct correct images (78 restricted prompts, 16 base seeds). \Cref{fig:dose-main} shows variety falling monotonically
with LoRA strength $\alpha$, and \cref{tab:debt-repaid} reports variety debt and repayment across all six calibrated models.

\IfFileExists{figures/fig_dose_main_auto.tex}{
\newcommand{\doseMainNoKLLo}{0.55$\pm$0.10}
\newcommand{\doseMainNoKLHi}{1.55$\pm$0.15}
\newcommand{\doseMainNoKLHiPct}{35\%}
\newcommand{\doseMainKLLo}{0.16$\pm$0.05}
\newcommand{\doseMainKLHi}{0.62$\pm$0.13}
\newcommand{\doseMainKLHiPct}{14\%}
\newcommand{\doseMainPickLo}{0.09$\pm$0.07}
\newcommand{\doseMainPickHi}{0.60$\pm$0.15}
\newcommand{\doseMainPickHiPct}{16\%}
}{}
\begin{figure}[t]
  \centering
  \includegraphics[width=\columnwidth]{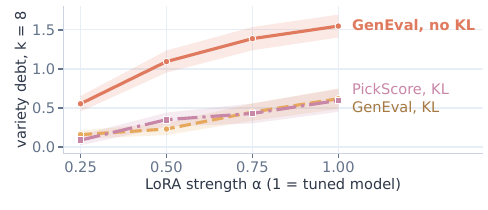}
  \caption{\textbf{The variety debt grows with LoRA strength} (no KL: \doseMainNoKLLo{} at $\alpha{=}0.25$ to \doseMainNoKLHi{}, \doseMainNoKLHiPct{} of the ideal, at $\alpha{=}1$).
  Debt at $k{=}8$ on all prompts, which bounds it from below (main \cref{fig:debt} gives it on restricted prompts); SD3.5-M on 150 GenEval and 100 PickScore prompts; benchmark verifier; bands: $\pm$1 bootstrap standard error over prompts.}
  \label{fig:dose-main}
\end{figure}

\makeatletter\@ifpackageloaded{colortbl}{\providecommand{\ourrow}{\rowcolor{gray!12}}}{\providecommand{\ourrow}{}}\makeatother
\providecommand{\method}{MOSAIC}
\begin{table*}[t]
  \centering
  \scriptsize
  \setlength{\tabcolsep}{3pt}
  \begin{tabular}{@{}ll c c c cccc@{}}
    \toprule
    & & & & & \multicolumn{4}{c}{share of the debt repaid} \\
    \cmidrule(l){6-9}
    model & judge & prompts (base seeds) & ideal / tuned & debt (\% of ideal) & \textbf{\method\ (ours)} & best single & plain rewrites & naive mixing \\
    \midrule
    SD3.5-M GenEval, no KL & detector & 124 (64) & 4.96 / 3.01 & \textbf{1.95\,$\pm$0.15} (39\%) & 93\% & 93\% & 66\% & 0\% \\
    SD3.5-M GenEval, KL & detector & 124 (64) & 5.02 / 4.02 & \textbf{1.00\,$\pm$0.13} (20\%) & 95\% & 82\% & $>$100\% & $-$1\% \\
    SD3.5-M PickScore, KL & Soft-TIFA & 95 (64) & 3.93 / 3.30 & \textbf{0.63\,$\pm$0.15} (16\%) & $>$100\% & 89\% & $>$100\% & $>$100\% \\
    FLUX.1-dev GenEval & detector & 93 (16) & 4.49 / 3.87 & \textbf{0.62\,$\pm$0.13} (14\%) & $>$100\% & $>$100\% & $>$100\% & 21\% \\
    FLUX.1-dev PickScore & Soft-TIFA & 82 (16) & 3.80 / 3.19 & \textbf{0.62\,$\pm$0.19} (16\%) & $>$100\% & $>$100\% & $>$100\% & $>$100\% \\
    SDXL Diffusion-DPO & Soft-TIFA & 76 (16) & 5.25 / 4.54 & \textbf{0.72\,$\pm$0.14} (14\%) & $>$100\% & 65\% & $>$100\% & 89\% \\
    \bottomrule
  \end{tabular}
  \caption{\textbf{Variety debt and the share each method repays, per model.} Restricted prompts (base has $\ge$8 correct images) of \method's evaluation set; debt $=$ ideal $-$ tuned distinct correct images at $k{=}8$; share repaid $=$ (method $-$ tuned) / debt at the tuned-accuracy target, held out. $>$100\%: more varied than the ideal (rewrites and diversity methods add variety the base never draws; for preference rewards the reference is the base's own variety). $\pm$: bootstrap standard error over prompts; \textbf{bold}: 95\% CI excludes 0.}
  \label{tab:debt-repaid}
\end{table*}

\subsection{Causal Prompt-Order Layout Collapse}
\label{sec:supp-housestyle}
On two-object prompts, three separately tuned SD3.5-M models place the first-named object on the left at similar size in
46--65\% of correct images (base 12\%; mirror stays 2--4\% vs.\ 5\% base), rising on 22/27 prompts despite the detector giving
identical verdicts on 96.5\% of horizontally mirrored base images (62.7\% vs.\ 62.7\% acc.). The same collapse holds on
FLUX.1-dev GenEval ($12.3\%{\to}41.1\%$; 300-prompt split $13.1\%{\to}36.5\%$) and unseen prompts on SD3.5-M no-KL
($18.5\%{\to}62.8\%$). Reversing prompt order (\emph{A and B} $\to$ \emph{B and A}) across all 27 two-object prompts
(\cref{tab:swap27}) flips $P(x_A{<}x_B)$ by 84.6--93.3\% on every tuned model vs.\ 19.1--24.3\% on bases. Testing pure
preference-tuned models via \texttt{swap27} sampling remains future work (our locked preference caches cover open prompts
without GenEval detector boxes, while multi-reward DiffusionNFT cannot isolate preference from GenEval tuning).

\begin{table*}[t]
  \centering
  \scriptsize
  \setlength{\tabcolsep}{3.0pt}
  \begin{tabular}{@{}l c cc c cc c@{}}
    \toprule
    model & \shortstack{acc.\,(\%)\\orig / swap} & $P_{\mathrm{orig}}(x_A{<}x_B)$ & $P_{\mathrm{swap}}(x_A{<}x_B)$ & \shortstack{flip [95\% CI]\\(orig$-$swap)} & $\Delta x_{\mathrm{orig}}$ & $\Delta x_{\mathrm{swap}}$ & \shortstack{$\Delta x$ shift [95\% CI]\\(swap$-$orig)} \\
    \midrule
    SD3.5-M base & 81.2 / 76.2 & 65.0\% & 41.6\% & \textbf{19.1\%} [4.0, 31.8] & -0.124 & +0.051 & \textbf{+0.162} [+0.076, +0.246] \\
    SD3.5-M Flow-GRPO, KL & 98.4 / 97.9 & 94.1\% & 9.7\% & \textbf{84.6\%} [77.7, 89.4] & -0.423 & +0.395 & \textbf{+0.819} [+0.755, +0.870] \\
    SD3.5-M Flow-GRPO, no KL & 94.2 / 96.3 & 96.8\% & 3.8\% & \textbf{93.3\%} [86.1, 98.8] & -0.462 & +0.439 & \textbf{+0.901} [+0.821, +0.972] \\
    SD3.5-M DiffusionNFT & 95.8 / 94.4 & 96.6\% & 6.1\% & \textbf{90.9\%} [84.1, 96.5] & -0.384 & +0.353 & \textbf{+0.743} [+0.685, +0.795] \\
    FLUX.1-dev base & 77.1 / 75.7 & 61.0\% & 38.5\% & \textbf{24.3\%} [12.4, 37.6] & -0.086 & +0.081 & \textbf{+0.170} [+0.088, +0.271] \\
    FLUX.1-dev Flow-GRPO & 94.7 / 93.5 & 92.9\% & 6.7\% & \textbf{85.6\%} [78.6, 92.4] & -0.328 & +0.322 & \textbf{+0.637} [+0.569, +0.707] \\
    \bottomrule
  \end{tabular}
  \caption{\textbf{Reversing object order in the prompt (\emph{A and B} $\to$ \emph{B and A}) flips left-to-right image placement by 85--93\% on every tuned model, vs.\ 19--24\% on the bases.} 27 paired two-object prompts, 16 seeds each (432 images per orientation). $x_A, x_B$: horizontal centres of the original first/second objects (normalized by width 512); $\Delta x = (x_A - x_B)/512$ ($<0$: $A$ left of $B$). $P_{\mathrm{orig}}$, $P_{\mathrm{swap}}$, $\Delta x_{\mathrm{orig}}$, and $\Delta x_{\mathrm{swap}}$ are pooled image-level means over correct images, whereas \texttt{flip} and $\Delta x$ shift are unweighted mean paired per-prompt differences (conditioned on prompts correct in both orientations: 27/27 for all models except FLUX base 24/27). 95\% prompt-cluster bootstrap CIs ($B{=}2000$).}
  \label{tab:swap27}
\end{table*}

\subsection{Additional Baselines, Rewrites, and Multi-\texorpdfstring{$k$}{k} Summary}
\label{sec:supp-rewrites}
\paragraph{APG and OSCAR.} \Cref{tab:apg-oscar} evaluates Adaptive Projected Guidance (APG, $w{=}4.5$)~\cite{sadat2025apg} and
OSCAR~\cite{wu2025oscar} on all 150 GenEval prompts: neither recovers lost variety on SD3.5-M no-KL (3.01 / 2.94 vs.\ 2.93
tuned, $-1.9$ / $-7.8$\,pt acc., trailing rewrites@0.75 by $-1.47$ / $-1.54$) or KL (APG 4.06 vs.\ 3.89 tuned, $-0.85$ vs.\
plain rewrites).

\paragraph{Rewrite failure ablation and rejection ideal.} Decomposing rewrite suffixes one type at a time on SD3.5-M no-KL
shows that setting/background suffixes drive the accuracy drop ($-7.7$\,pt counting, $-5.1$\,pt position, $-2.8$\,pt overall)
while adding the most layout/DINOv2 variety; object-colour suffixes cost $-5.6$\,pt on two-object prompts; style/viewpoint
suffixes cost $<2$\,pt and add little variety. Without rewrites, LoRA~0.75 alone is slightly more accurate than full LoRA
($+1.2$\,pt). On 150 prompts, \portfolio beats plain rewrites on 69\% of prompts (77\% on counting, median $+0.66$) and tuned
on 91\% (median $+1.36$). Against rejection sampling of the 64-seed base on 124 restricted prompts ($4.96$ at $1.70\times$
calls), \portfolio reaches $4.83$ (97\% of ideal) at $1\times$ compute (KL: $5.02$ at $1.66\times$ vs.\ $4.97$).
\Cref{tab:final-supp} summarizes \portfolio across grid sizes $k\in\{4,8,16\}$ and held-out Soft-TIFA.

\providecommand{\method}{MOSAIC}
\begin{table}[t]
  \centering
  \scriptsize
  \setlength{\tabcolsep}{1.6pt}
  \begin{tabular}{@{}l c ccc cc c@{}}
    \toprule
    model / method & \shortstack{acc.\\(\%)} & $\Cov_4$ & $\Cov_8$ & $\Cov_{16}$ & \shortstack{Pick-\\Score} & \shortstack{HPS\\v2.1} & \shortstack{$\Delta\Cov_8$ vs.\\tuned} \\
    \midrule
    \multicolumn{8}{@{}l}{\textbf{SD3.5-M GenEval, no KL} ($P{=}150$)} \\
    base & 63.2 & 1.91 & 3.25 & 5.44 & 22.66 & 29.25 & -- \\
    tuned & 95.2 & 2.09 & 2.93 & 3.98 & 21.54 & 23.93 & -- \\
    APG ($w{=}4.5$) & 93.2 & 2.12 & 3.01 & 4.13 & 21.43 & 23.13 & \textcolor{green!50!black}{+0.08\,$\pm$0.05} \\
    OSCAR & 87.4 & 2.05 & 2.94 & 4.05 & 21.24 & 22.90 & \textcolor{green!50!black}{+0.01\,$\pm$0.08} \\
    plain rewrites & 93.2 & 2.59 & 4.15 & 6.43 & 21.47 & 23.82 & -- \\
    rewrites@0.75 & 94.5 & 2.74 & 4.48 & 7.15 & 22.12 & 26.45 & -- \\
    \midrule
    \multicolumn{8}{@{}l}{\textbf{SD3.5-M GenEval, KL} ($P{=}150$)} \\
    base & 63.2 & 1.91 & 3.25 & 5.44 & 22.66 & 29.25 & -- \\
    tuned & 92.2 & 2.50 & 3.89 & 5.81 & 22.97 & 29.57 & -- \\
    APG ($w{=}4.5$) & 91.6 & 2.57 & 4.06 & 6.25 & 22.81 & 28.56 & \textcolor{green!50!black}{\textbf{+0.17\,$\pm$0.06}} \\
    plain rewrites & 90.3 & 2.88 & 4.91 & 8.15 & 22.76 & 28.52 & -- \\
    rewrites@0.75 & 87.7 & 2.83 & 4.85 & 8.07 & 22.82 & 28.88 & -- \\
    \bottomrule
  \end{tabular}
  \caption{\textbf{APG ($w{=}4.5$) and OSCAR fail to recover the tuned model's lost variety on all 150 \texttt{geneval150} prompts.} Protocol~v1 (layout $\times$ open colours), U-statistic estimator. $\Delta\Cov_8$ vs.\ tuned: paired bootstrap mean $\pm$ SE (\textbf{bold}: 95\% CI excludes 0). On no-KL, APG trails plain rewrites by $-$1.14\,$\pm$0.11 and rewrites@0.75 by $-$1.47\,$\pm$0.12; OSCAR loses 7.8\,pt accuracy and trails plain rewrites by $-$1.21\,$\pm$0.11 and rewrites@0.75 by $-$1.54\,$\pm$0.12. On KL, APG trails plain rewrites by $-$0.85\,$\pm$0.10.}
  \label{tab:apg-oscar}
\end{table}

\makeatletter\@ifpackageloaded{colortbl}{\providecommand{\ourrow}{\rowcolor{gray!12}}}{\providecommand{\ourrow}{}}\makeatother
\providecommand{\method}{MOSAIC}
\begin{table*}[t]
  \centering
  \scriptsize
  \setlength{\tabcolsep}{2.6pt}
  \begin{tabular}{@{}ll ccc c ccc@{}}
    \toprule
    & & \multicolumn{3}{c}{\textbf{\method\ (distinct / acc.\,\%)}} & \multicolumn{3}{c}{$k{=}8$ gain vs.\ reference} \\
    \cmidrule(lr){3-5}\cmidrule(l){6-8}
    model & judge & $k{=}4$ & $k{=}8$ & $k{=}16$ & vs.\ strongest ref. & vs.\ plain rewrites & vs.\ naive mixing \\
    \midrule
    SD3.5-M GenEval, no KL & detector & 2.74 / 93.5 & 4.49 / 93.7 & 7.14 / 93.7 & \textcolor{green!50!black}{+0.07\,$\pm$0.16} & \textcolor{green!50!black}{+0.34\,$\pm$0.19} & \textcolor{green!50!black}{\textbf{+1.56\,$\pm$0.21}} \\
    \ourrow SD3.5-M GenEval, no KL & Soft-TIFA & 2.84 / 93.4 & 4.73 / 93.0 & 7.65 / 92.5 & \textcolor{red!70!black}{$-$0.02\,$\pm$0.08} & \textcolor{green!50!black}{\textbf{+0.54\,$\pm$0.10}} & \textcolor{green!50!black}{\textbf{+1.72\,$\pm$0.18}} \\
    SD3.5-M GenEval, KL & detector & 2.83 / 90.3 & 4.79 / 90.3 & 7.86 / 90.2 & \textcolor{green!50!black}{+0.15\,$\pm$0.17} & \textcolor{red!70!black}{$-$0.09\,$\pm$0.19} & \textcolor{green!50!black}{\textbf{+0.92\,$\pm$0.23}} \\
    SD3.5-M GenEval, KL & Soft-TIFA & 2.95 / 94.1 & 5.01 / 94.2 & 8.31 / 94.0 & \textcolor{green!50!black}{+0.02\,$\pm$0.10} & \textcolor{red!70!black}{$-$0.01\,$\pm$0.06} & \textcolor{green!50!black}{\textbf{+1.08\,$\pm$0.14}} \\
    \midrule
    FLUX.1-dev GenEval & detector & 2.54 / 86.6 & 4.12 / 86.8 & 6.48 / 86.9 & \textcolor{green!50!black}{+0.22\,$\pm$0.19} & {\color{gray}$-$0.41\,$\pm$0.27}$^\dagger$ & \textcolor{green!50!black}{\textbf{+0.51\,$\pm$0.29}} \\
    FLUX.1-dev PickScore & Soft-TIFA & 2.89 / 84.9 & 4.91 / 84.7 & 7.64 / 84.6 & \textcolor{green!50!black}{+0.78\,$\pm$0.44} & {\color{gray}$-$0.19\,$\pm$0.42}$^\dagger$ & \textcolor{green!50!black}{\textbf{+1.22\,$\pm$0.40}} \\
    SD3.5-M PickScore, KL & Soft-TIFA & 2.78 / 85.0 & 4.45 / 84.7 & 7.04 / 84.7 & \textcolor{green!50!black}{+0.40\,$\pm$0.38} & {\color{gray}$-$0.85\,$\pm$0.42}$^\dagger$ & \textcolor{green!50!black}{+0.37\,$\pm$0.39} \\
    SDXL Diffusion-DPO & Soft-TIFA & 2.59 / 79.7 & 4.27 / 79.7 & 6.91 / 79.5 & \textcolor{green!50!black}{+0.03\,$\pm$0.15} & {\color{gray}$-$0.89\,$\pm$0.24}$^\dagger$ & \textcolor{green!50!black}{+0.01\,$\pm$0.16} \\
    \bottomrule
  \end{tabular}
  \caption{\textbf{\method\ scales smoothly across grid sizes $k{\in}\{4,8,16\}$ and held-out Soft-TIFA at the tuned-accuracy target.} Held-out means over 50 halvings (paper menu; architecture-adapted $k{=}8$ results in main Tab.~\ref{tab:pairs}). On SD3.5-M no-KL under Soft-TIFA, \method\ significantly beats plain rewrites at every grid size ($+0.24{\pm}0.05$ at $k{=}4$, $+0.54{\pm}0.10$ at $k{=}8$, $+1.14{\pm}0.21$ at $k{=}16$; restricted-prompt detector $k{=}8$: $+0.53{\pm}0.10$, \cref{tab:colourfree-debt}). $\pm$: bootstrap SE over prompts; \textbf{bold}: 95\% CI excludes 0; $^\dagger$plain rewrites miss the accuracy target.}
  \label{tab:final-supp}
\end{table*}

\subsection{Quality-Constrained Mixing, Safety Margins, and Disjoint Seeds}
\label{sec:supp-uniform}
\paragraph{Joint preference-quality retention.} Optimizing Soft-TIFA alone drops PickScore by $0.57{\pm}0.12$ (SD3.5-M) and
$0.58{\pm}0.12$ (FLUX) and HPSv2.1 by $0.43{\pm}0.23$ (SDXL DPO)---31--53\% of the tuned$-$base gap. Enforcing $\ge 75\%$
preference-gain retention (\cref{tab:quality-supp}) disqualifies every single rewrite setting, so \portfolio switches to
multi-setting mixes that significantly beat the best jointly feasible single setting in leak-free 50-halving paired bootstrap:
FLUX PickScore ($+1.25{\pm}0.21$ at $\ge 75\%$, $+0.45{\pm}0.12$ at $\ge 90\%$), SDXL DPO ($+0.26{\pm}0.12$ PickScore,
$+0.29{\pm}0.13$ HPSv2.1 at $\ge 75\%$), and SD3.5-M PickScore at $\ge 50\%$ ($+0.75{\pm}0.36$; $+0.47{\pm}0.29$ n.s.\ at
$\ge 75\%$).

\paragraph{Calibration safety margin and disjoint-seed validation.} At zero margin, finite-sample selection on
$P_{\mathrm{sel}}{=}50\text{--}75$ yields 46--74\% held-out target-meeting (\cref{tab:margin-sweep}a). Adding a $+1.0$\,pt
safety margin lifts feasibility to 76--90\% across all six models; under joint PickScore $\ge 75\%$ (\cref{tab:margin-sweep}b,
computed on the exact \cref{tab:quality-supp} splits and 2-D pool), a $+1.0$\,pt/$+0.05$ margin lifts joint feasibility to
100\% on FLUX ($4.18$, $+1.21$ vs.\ tuned), 80\% on SD3.5-M ($3.81$), and 90\% on SDXL ($4.01$). Finally, drawing fresh
disjoint seeds ($j{=}16\text{--}23$) for both modal base/tuned mixes (\cref{tab:indep-val}) confirms our marginal-product
estimator is slightly conservative ($+0.23$ $[+0.07,+0.39]$ on SD3.5-M PickScore; $+0.04$ $[-0.12,+0.20]$ on SDXL DPO) and
reconciles main Tab.~\ref{tab:pairs} with fixed modal mixes.

\makeatletter\@ifpackageloaded{colortbl}{\providecommand{\ourrow}{\rowcolor{gray!12}}}{\providecommand{\ourrow}{}}\makeatother
\providecommand{\method}{MOSAIC}
\begin{table*}[t]
  \centering
  \scriptsize
  \setlength{\tabcolsep}{2.2pt}
  \begin{tabular}{@{}l l c c cccc c@{}}
    \toprule
    model / method & modal choice & \shortstack{distinct correct\\($\Delta$ vs.\ tuned)} & \shortstack{$\Delta$ vs.\\best single} & \shortstack{Soft-TIFA\\(\%)} & PickScore & HPSv2.1 & \shortstack{Image-\\Reward} & \shortstack{meets\\(\%)} \\
    \midrule
    \multicolumn{9}{@{}l}{\textbf{SD3.5-M PickScore, KL} ($P{=}100$)} \\
    base & base $\times$8 & 3.78 (\textcolor{green!50!black}{\textbf{+0.67}}) & -- & 84.3 & 22.32 & 29.37 & 1.08 & -- \\
    tuned & tuned $\times$8 & 3.11 (--) & -- & 86.6 & 23.38 & 32.21 & 1.36 & -- \\
    plain rewrites & rewr. $\times$8 & 5.30 (\textcolor{green!50!black}{\textbf{+2.18}}) & -- & 80.3 & 22.95 & 30.40 & 1.13 & -- \\
    rewrites@0.75 & rewr.\,@0.75 $\times$8 & 5.46 (\textcolor{green!50!black}{\textbf{+2.34}}) & -- & 80.6 & 22.78 & 30.03 & 1.09 & -- \\
    \ourrow \method\ (Soft-TIFA only) & tuned $\times$3, base $\times$5 & 4.50 (\textcolor{green!50!black}{\textbf{+1.39}}) & -- & 84.5 & 22.81 & 30.67 & 1.20 & -- \\
    \method\ + Pick $\ge$50\% gap & tuned $\times$3, sw.\,$\tau{=}0.4$ $\times$5 & 4.44 (\textcolor{green!50!black}{\textbf{+1.32}}) & \textcolor{green!50!black}{\textbf{+0.75\,$\pm$0.36}} & 84.4 & 23.01 & 31.12 & 1.24 & 52\% \\
    \method\ + Pick $\ge$75\% gap & tuned $\times$6, rewr.\,@0.5 $\times$2 & 4.17 (\textcolor{green!50!black}{\textbf{+1.06}}) & \textcolor{green!50!black}{+0.47\,$\pm$0.29} & 84.5 & 23.18 & 31.55 & 1.27 & 62\% \\
    \method\ + Pick $\Delta{\le}0.25$ & tuned $\times$6, rewr.\,@0.5 $\times$2 & 4.13 (\textcolor{green!50!black}{\textbf{+1.01}}) & \textcolor{green!50!black}{+0.43\,$\pm$0.28} & 84.6 & 23.18 & 31.56 & 1.28 & 66\% \\
    \method\ + Pick $\ge$90\% gap & tuned $\times$6, rewr. $\times$2 & 3.74 (\textcolor{green!50!black}{\textbf{+0.63}}) & \textcolor{green!50!black}{+0.47\,$\pm$0.24} & 85.5 & 23.28 & 31.89 & 1.32 & 40\% \\
    \method\ + Pick $\Delta{\le}0.00$ & tuned $\times$8 & 3.11 (+0.00) & +0.00\,$\pm$0.00 & 86.6 & 23.38 & 32.21 & 1.36 & 100\% \\
    \midrule
    \multicolumn{9}{@{}l}{\textbf{FLUX.1-dev PickScore} ($P{=}100$)} \\
    base & base $\times$8 & 3.32 (\textcolor{green!50!black}{+0.36}) & -- & 80.6 & 22.84 & 31.19 & 1.14 & -- \\
    tuned & tuned $\times$8 & 2.97 (--) & -- & 86.5 & 23.95 & 32.81 & 1.40 & -- \\
    plain rewrites & rewr. $\times$8 & 5.11 (\textcolor{green!50!black}{\textbf{+2.14}}) & -- & 84.5 & 23.41 & 30.68 & 1.13 & -- \\
    rewrites@0.75 & rewr.\,@0.75 $\times$8 & 5.33 (\textcolor{green!50!black}{\textbf{+2.36}}) & -- & 85.9 & 23.38 & 31.08 & 1.17 & -- \\
    \ourrow \method\ (Soft-TIFA only) & rewr.\,@0.75 $\times$8 & 5.21 (\textcolor{green!50!black}{\textbf{+2.25}}) & -- & 85.4 & 23.37 & 31.23 & 1.18 & -- \\
    \method\ + Pick $\ge$75\% gap & tuned $\times$4, rewr.\,@0.75 $\times$4 & 4.42 (\textcolor{green!50!black}{\textbf{+1.45}}) & \textcolor{green!50!black}{\textbf{+1.25\,$\pm$0.21}} & 86.3 & 23.69 & 32.02 & 1.30 & 52\% \\
    \method\ + Pick $\Delta{\le}0.25$ & tuned $\times$5, rewr.\,@0.75 $\times$3 & 4.28 (\textcolor{green!50!black}{\textbf{+1.32}}) & \textcolor{green!50!black}{\textbf{+1.12\,$\pm$0.18}} & 86.4 & 23.73 & 32.13 & 1.31 & 86\% \\
    \method\ + Pick $\ge$90\% gap & tuned $\times$3, sw.\,$\tau{=}0.2$ $\times$5 & 3.56 (\textcolor{green!50!black}{\textbf{+0.59}}) & \textcolor{green!50!black}{\textbf{+0.45\,$\pm$0.12}} & 86.2 & 23.85 & 32.68 & 1.38 & 68\% \\
    \method\ + Pick $\Delta{\le}0.00$ & LoRA\,0.75 $\times$2, CFG\,2.5 $\times$6 & 3.22 (\textcolor{green!50!black}{+0.25}) & \textcolor{green!50!black}{+0.19\,$\pm$0.08} & 87.5 & 23.95 & 32.76 & 1.39 & 62\% \\
    \midrule
    \multicolumn{9}{@{}l}{\textbf{SDXL Diffusion-DPO} ($P{=}100$)} \\
    base & base $\times$8 & 4.27 (\textcolor{green!50!black}{+0.35}) & -- & 76.6 & 22.22 & 27.12 & 0.66 & -- \\
    tuned & tuned $\times$8 & 3.92 (--) & -- & 81.9 & 22.43 & 28.52 & 0.98 & -- \\
    plain rewrites & rewr. $\times$8 & 5.16 (\textcolor{green!50!black}{\textbf{+1.24}}) & -- & 74.7 & 22.06 & 26.96 & 0.63 & -- \\
    rewrites@0.75 & rewr.\,@0.75 $\times$8 & 5.12 (\textcolor{green!50!black}{\textbf{+1.20}}) & -- & 73.6 & 22.07 & 26.80 & 0.59 & -- \\
    \ourrow \method\ (Soft-TIFA only) & tuned $\times$6, base $\times$2 & 4.27 (\textcolor{green!50!black}{\textbf{+0.35}}) & -- & 79.7 & 22.35 & 28.09 & 0.88 & -- \\
    \method\ + Pick $\ge$75\% gap & tuned $\times$6, base $\times$2 & 4.23 (\textcolor{green!50!black}{\textbf{+0.31}}) & \textcolor{green!50!black}{\textbf{+0.26\,$\pm$0.12}} & 80.2 & 22.39 & 28.17 & 0.91 & 64\% \\
    \method\ + Pick $\Delta{\le}0.25$ & tuned $\times$6, rewr. $\times$2 & 4.43 (\textcolor{green!50!black}{\textbf{+0.51}}) & \textcolor{green!50!black}{\textbf{+0.43\,$\pm$0.20}} & 79.3 & 22.34 & 28.04 & 0.87 & 40\% \\
    \method\ + Pick $\ge$90\% gap & tuned $\times$6, LoRA\,0.25 $\times$2 & 4.13 (\textcolor{green!50!black}{\textbf{+0.21}}) & \textcolor{green!50!black}{+0.16\,$\pm$0.10} & 80.5 & 22.42 & 28.26 & 0.93 & 68\% \\
    \method\ + Pick $\Delta{\le}0.00$ & rev.\,$\tau{=}0.2$ $\times$7, rewr. $\times$1 & 4.04 (\textcolor{green!50!black}{+0.12}) & \textcolor{green!50!black}{+0.10\,$\pm$0.08} & 80.7 & 22.44 & 28.31 & 0.95 & 64\% \\
    \method\ + HPSv2.1 $\ge$75\% gap & tuned $\times$6, base $\times$2 & 4.24 (\textcolor{green!50!black}{\textbf{+0.32}}) & \textcolor{green!50!black}{\textbf{+0.29\,$\pm$0.13}} & 80.1 & 22.36 & 28.19 & 0.90 & 54\% \\
    \bottomrule
  \end{tabular}
  \caption{\textbf{Jointly constraining Soft-TIFA accuracy and preference quality retains most of \method's variety recovery, and multi-setting mixing significantly beats the best jointly feasible single setting on all three preference models (FLUX and SDXL at $\ge$75\%, SD3.5-M at $\ge$50\%).} $k{=}8$, held-out means over 50 halvings (unconstrained \method: Soft-TIFA target only). ``$\ge$50\% / $\ge$75\% / $\ge$90\% gap'': keep at least 50\% / 75\% / 90\% of the tuned$-$base PickScore (or HPSv2.1) gain; ``$\Delta{\le}c$'': allow at most $c$ PickScore drop below the tuned model. $\Delta$ vs.\ best single: leak-free 50-halving paired bootstrap difference (\method\ minus best jointly feasible single setting chosen on each calibration half, $B{=}500$; SD3.5-M beats best single significantly at $\ge$50\%, $+0.75{\pm}0.36$, and non-significantly at $\ge$75\%, $+0.47{\pm}0.29$; SDXL's modal $\ge$75\% mix \texttt{tuned}$\times$6 + \texttt{base}$\times$2 is a tuned/base split). meets: share of selection halves whose held-out mean satisfies both constraints (see \cref{tab:margin-sweep}b for calibration safety margins raising feasibility to 80--100\%). \textbf{bold}: 95\% bootstrap CI excludes 0.}
  \label{tab:quality-supp}
\end{table*}

\begin{table*}[t]
  \centering
  \scriptsize
  \setlength{\tabcolsep}{2.6pt}
  \textbf{(a) Fresh independent-seed mixed grids ($j{=}16\text{--}23$) vs.\ locked-seed ($j{=}0\text{--}15$) estimators}\par\vspace{2pt}
  \begin{tabular}{@{}l cc cccc c c@{}}
    \toprule
    mixed grid & \shortstack{base / tuned\\$\Cov_8$ (old)} & \shortstack{indep.\\($j{=}16\text{--}23$)} & \shortstack{cross-\\pool} & \shortstack{paired\\($j{=}0\text{--}7$)} & \shortstack{product\\est.\ ($0\text{--}15$)} & \shortstack{indep.\ $-$ prod.\\{[95\% CI]}} & \shortstack{pass@8\\indep / prod.} & \shortstack{acc.\,(\%)\\indep / prod.} \\
    \midrule
    SD3.5-M PickScore, KL (5 base + 3 tuned) & 3.78 / 3.14 & 4.06 & 4.12 & 4.13 & 3.84 & \textcolor{green!50!black}{\textbf{+0.23}} [+0.07, +0.39] & 0.959 / 0.945 & 84.7 / 85.2 \\
    SDXL Diffusion-DPO (2 base + 6 tuned) & 4.24 / 3.92 & 3.93 & 3.94 & 4.33 & 3.89 & \textcolor{green!50!black}{+0.04} [-0.12, +0.20] & 0.943 / 0.931 & 77.9 / 80.0 \\
    \bottomrule
  \end{tabular}
  \par\vspace{5pt}\textbf{(b) Exact reconciliation of main Tab.~\ref{tab:pairs} (50-halving \method) with panel~(a) fixed modal mixes}\par\vspace{2pt}
  \begin{tabular}{@{}l c c c c c c@{}}
    \toprule
    model (modal mix) & \shortstack{Tab.~\ref{tab:pairs}\\50-halv.\ mean} & \shortstack{modal / rewr.\\halvings (of 50)} & \shortstack{fixed modal\\hypergeom ($0\text{--}15$)} & \shortstack{multinomial\\plug-in (= prod.)} & \shortstack{fresh indep.\\($j{=}16\text{--}23$)} & \shortstack{fresh tuned\\$\Cov_8$ / acc.\,(\%)} \\
    \midrule
    SD3.5-M PickScore, KL (3T+5B) & 4.50 (84.5\%) & 8 / 32 (rewr.\ 4.75) & 4.10 (85.2\%) & 3.84 ($-0.27$ bias) & 4.06 (84.7\%) & 3.11 / 85.0\% \\
    SDXL Diffusion-DPO (6T+2B) & 4.26 / 4.27 (79.7\%) & 17 / 15 (rewr.\ 4.35) & 4.22 (80.0\%) & 3.89 ($-0.34$ bias) & 3.93 (77.9\%) & 3.56 / 78.1\% \\
    \bottomrule
  \end{tabular}
  \caption{\textbf{Fresh independent-seed mixed grids ($j{=}16\text{--}23$) match or exceed the marginal-product estimator, and panel~(b) exactly reconciles main Tab.~\ref{tab:pairs} with panel~(a).} 100 open prompts, Soft-TIFA judge, joint VLM-attribute mode tuples. (a) ``indep.'': averaged over all $\binom{8}{n_{\mathrm{tuned}}}$ disjoint-seed assignments on $j{=}16\text{--}23$; ``cross-pool'': base from $j{=}0\text{--}15$ + tuned from $j{=}16\text{--}23$ (50 draws); 95\% prompt-cluster bootstrap CIs ($B{=}2000$); \textbf{bold}: CI excludes 0. (b) Three exact mechanisms separate Tab.~\ref{tab:pairs} from panel~(a): (i)~Tab.~\ref{tab:pairs} averages all 50 halvings including non-modal rewrite halvings ($32/50$ on SD3.5-M PickScore averaging 4.75 vs.\ fixed modal hypergeom 4.10; $15/50$ on SDXL DPO averaging 4.35 vs.\ 4.22; SDXL DPO rounds to $4.26$ under the architecture-adapted menu, $4.264$, vs.\ $4.27$ under the paper/2-D pool, $4.267$); (ii)~panel~(a) \texttt{product est.}\ uses the with-replacement multinomial plug-in ($-0.27$ / $-0.34$ downward finite-pool bias vs.\ unbiased hypergeometric); (iii)~on $j{=}16\text{--}23$, SD3.5-M PickScore matches hypergeom closely ($4.06$ vs.\ $4.10$), while SDXL DPO tuned itself shifted ($3.92/81.4\%$ full-100 mean [$81.9\%$ 50-halving eval mean in \cref{tab:quality-supp}] ${\to}3.56/78.1\%$), yet 6T+2B still gains $+0.37$ over tuned ($3.93$ vs.\ $3.56$).}
  \label{tab:indep-val}
\end{table*}

\makeatletter\@ifpackageloaded{colortbl}{\providecommand{\ourrow}{\rowcolor{gray!12}}}{\providecommand{\ourrow}{}}\makeatother
\providecommand{\method}{MOSAIC}
\begin{table*}[t]
  \centering
  \scriptsize
  \setlength{\tabcolsep}{2.6pt}
  \textbf{(a) Held-out accuracy target-meeting rate ($A_8^{\mathrm{test}}{\ge}A_{\mathrm{tuned}}^{\mathrm{test}}{-}2$\,pt, 50 halvings) and calibration margin sweep}\par\vspace{2pt}
  \begin{tabular}{@{}l cccc cc cc@{}}
    \toprule
    model & \shortstack{\method\\($+$0.0\,pt)} & \shortstack{best\\single} & \shortstack{plain\\RW} & \shortstack{naive\\mix} & \shortstack{\method\ $+$0.5\,pt\\meets (\%)} & \shortstack{\method\ $+$0.5\,pt\\$\Cov_8$ / acc.\,(\%)} & \shortstack{\textbf{\method\ $+$1.0\,pt}\\\textbf{meets (\%)}} & \shortstack{\method\ $+$1.0\,pt\\$\Cov_8$ / acc.\,(\%)} \\
    \midrule
    SD3.5-M GenEval, no KL & 72\% & 82\% & 48\% & 100\% & 86\% & 4.41 / 94.0 & \textbf{90\%} & 4.32 / 94.3 \\
    SD3.5-M GenEval, KL & 58\% & 56\% & 60\% & 100\% & 62\% & 4.67 / 90.4 & \textbf{76\%} & 4.46 / 90.7 \\
    FLUX.1-dev GenEval & 60\% & 80\% & 12\% & 100\% & 78\% & 3.95 / 87.4 & \textbf{88\%} & 3.84 / 87.8 \\
    FLUX.1-dev PickScore & 74\% & 66\% & 60\% & 62\% & 72\% & 5.11 / 85.3 & \textbf{76\%} & 4.83 / 85.4 \\
    SD3.5-M PickScore, KL & 68\% & 72\% & 0\% & 80\% & 76\% & 4.34 / 84.9 & \textbf{82\%} & 4.20 / 85.4 \\
    SDXL Diffusion-DPO & 46\% & 52\% & 0\% & 64\% & 68\% & 4.20 / 80.2 & \textbf{88\%} & 4.09 / 80.8 \\
    \bottomrule
  \end{tabular}
  \par\vspace{5pt}\textbf{(b) Joint Soft-TIFA + PickScore ($\ge$75\% gap, exact \cref{tab:quality-supp} protocol) calibration margin sweep}\par\vspace{2pt}
  \begin{tabular}{@{}l c c c c c l@{}}
    \toprule
    model & margin (acc, PickScore) & $\Cov_8$ & $\Delta$ vs.\ tuned & \shortstack{meets\\acc.\,(\%)} & \shortstack{meets\\Pick (\%)} & \shortstack{\textbf{meets both (\%)}\\/ modal choice} \\
    \midrule
    FLUX.1-dev PickScore & $+$0.0\,pt, $+$0.00 & 4.42 & +1.45 & 100\% & 52\% & 52\% (4T + 4 rewr.\,@0.75) \\
    & $+$0.5\,pt, $+$0.03 & 4.27 & +1.30 & 100\% & 94\% & 94\% (5T + 3 rewr.\,@0.75) \\
    \ourrow & $+$1.0\,pt, $+$0.05 & 4.18 & +1.21 & 100\% & 100\% & \textbf{100\%} (5T + 3 rewr.\,@0.75) \\
    \midrule
    SD3.5-M PickScore, KL & $+$0.0\,pt, $+$0.00 & 4.17 & +1.06 & 64\% & 88\% & 62\% (6T + 2 rewr.\,@0.5) \\
    & $+$0.5\,pt, $+$0.03 & 3.94 & +0.83 & 78\% & 100\% & 78\% (6T + 2 rewr.\,@0.5) \\
    \ourrow & $+$1.0\,pt, $+$0.05 & 3.81 & +0.70 & 80\% & 100\% & \textbf{80\%} (5T + 3 sw.\,$\tau{=}0.2$) \\
    & $+$1.0\,pt, $+$0.10 & 3.76 & +0.64 & 86\% & 100\% & \textbf{86\%} ($\eta{=}0.8$ $\times$8) \\
    \midrule
    SDXL Diffusion-DPO & $+$0.0\,pt, $+$0.00 & 4.23 & +0.31 & 74\% & 82\% & 64\% (6T + 2 base) \\
    & $+$0.5\,pt, $+$0.03 & 4.11 & +0.20 & 76\% & 98\% & 74\% (6T + 2 LoRA\,0.25) \\
    \ourrow & $+$1.0\,pt, $+$0.05 & 4.01 & +0.09 & 90\% & 100\% & \textbf{90\%} (7T + 1 LoRA\,0.25) \\
    & $+$1.0\,pt, $+$0.10 & 3.97 & +0.05 & 90\% & 100\% & \textbf{90\%} (rev.\,$\tau{=}0.2$ $\times$8) \\
    \bottomrule
  \end{tabular}
  \caption{\textbf{Adding a small calibration safety margin raises held-out target-meeting rates to 76--90\% across all six models (and 80--100\% under joint PickScore constraints) while preserving variety gains.} (a) At zero margin, finite-sample selection on $P_{\mathrm{sel}}{=}50\text{--}75$ prompts gives 46--74\% held-out target-meeting (similar to best single, 52--82\%, while plain rewrites hit 0\% on two preference models). Tightening the calibration target by $+1.0$\,pt lifts held-out feasibility to 76--90\% at modest $\Cov_8$ cost. (b) Computed on the exact same 50 halvings, 2-D $(\lambda_a,\lambda_q)$ candidate pool, and mode definition as \cref{tab:quality-supp} (matching all zero-margin rows identically: $4.42/4.17/4.23$ and $52\%/62\%/64\%$). Adding a $+1.0$\,pt / $+0.05$ safety margin raises joint feasibility to 100\% on FLUX.1-dev PickScore (keeping 5T+3 rewr.\,@0.75, $\Cov_8{=}4.18$, $+1.21$ vs.\ tuned, $+1.03$ vs.\ best single), 80\% on SD3.5-M PickScore (5T+3 sw.\,$\tau{=}0.2$, $3.81$), and 90\% on SDXL DPO (7T+1 LoRA\,0.25, $4.01$); tightening to $+0.10$ shifts SD3.5-M/SDXL to single settings ($\eta{=}0.8$ / rev.\,$\tau{=}0.2$).}
  \label{tab:margin-sweep}
\end{table*}

\subsection{Prompt and Out-of-Distribution Transfer}
\label{sec:supp-transfer}
Fitting \portfolio on all 150 paper GenEval prompts (SD3.5-M no-KL) and evaluating on 150 unseen GenEval prompts yields
$4.13{\pm}0.21$ distinct correct images at 93.5\% accuracy ($+54\%$ over tuned $2.69$ at 94.6\%), matching a direct refit on
the unseen prompts ($4.12{\pm}0.33$); all fits select rewrites@0.75 for $k\in\{4,8,16\}$, whereas plain rewrites miss the
target ($3.95$ at 91.2\%). Transferred zero-shot out-of-distribution to 100 open prompts (\cref{tab:ood-open}, pairing frozen
rewrites@0.75 with open-prompt rewriter \texttt{v2}), the frozen recipe lifts $\Cov_8$ from $2.61$ to $4.99$ ($+2.37{\pm}0.17$
vs.\ tuned, $+1.08{\pm}0.12$ vs.\ plain rewrites), Soft-TIFA from 69.1\% to 76.0\%, and all preference scores.

\begin{table*}[t]
  \centering
  \scriptsize
  \setlength{\tabcolsep}{5.0pt}
  \begin{tabular}{@{}l c c ccc cc c@{}}
    \toprule
    method & \shortstack{Soft-\\TIFA} & pass@8 & $\Cov_4$ & $\Cov_8$ & $\Cov_{16}$ & \shortstack{Pick-\\Score} & \shortstack{HPS\\v2.1} & \shortstack{$\Delta\Cov_8$ vs.\\tuned} \\
    \midrule
    SD3.5-M base & 84.4 & 0.952 & 2.39 & 3.78 & 5.75 & 22.33 & 29.44 & \textcolor{green!50!black}{\textbf{+1.17\,$\pm$0.20}} \\
    tuned (GenEval, no KL) & 69.1 & 0.845 & 1.77 & 2.61 & 3.68 & 21.02 & 22.57 & -- \\
    plain rewrites (v2) & 67.8 & 0.837 & 2.26 & 3.90 & 6.46 & 20.91 & 22.38 & \textcolor{green!50!black}{\textbf{+1.29\,$\pm$0.16}} \\
    \ourrow rewrites@0.75 (v2, frozen recipe) & 76.0 & 0.902 & 2.74 & 4.99 & 8.77 & 21.56 & 25.17 & \textcolor{green!50!black}{\textbf{+2.37\,$\pm$0.17}} \\
    \bottomrule
  \end{tabular}
  \caption{\textbf{The frozen GenEval no-KL recipe (rewrites@0.75) transfers zero-shot to 100 out-of-distribution open prompts, improving accuracy, variety, and preference quality.} Soft-TIFA judge, joint VLM-attribute modes, 16 seeds. Over plain rewrites (v2), rewrites@0.75 gains $+$1.08\,$\pm$0.12 $\Cov_8$ and $+$8.2\,pt Soft-TIFA (both 95\% CIs exclude 0).}
  \label{tab:ood-open}
\end{table*}

\subsection{Colour-Free, Base-Support, and IIA Robustness}
\label{sec:supp-robust}
\Cref{tab:colourfree-debt} confirms colour-free and perceptual (DINOv2/DreamSim) variety debt and repayment under both GenEval
and Soft-TIFA judges, including matched 64-seed base DINOv2 ($P{=}124$) and KL DreamSim debt ($1.11{\pm}0.16$).
\Cref{tab:base-support} decomposes $\Cov_8$ into modes inside the 64-seed base support ($\Cov_8^{\mathrm{in}}$) vs.\ extrinsic
rewrite novelty ($\Cov_8^{\mathrm{ext}}$) with TV/JSD to the base conditional: on no-KL, 91.3\% of plain rewrites'
\texttt{main} gain is extrinsic (3.2\% in-support debt repaid), whereas \portfolio recovers 6.2$\times$ more base-support debt
(19.9\% \texttt{main}, 34.3\% \texttt{layout}) and lowers TV ($0.858{\to}0.739$); on KL, plain rewrites ($-6.5\%$) and
\portfolio (selecting plain rewrites under unconstrained $\Cov_8$: $-4.8\%$, TV $0.703$) lose base modes while LoRA-blended
rewrites (\texttt{@0.5}) recover $+7.1\%$ (\texttt{main}) / $+39.2\%$ (\texttt{layout}). Finally, \cref{tab:iia-codebook}
freezes a menu-independent base-only DINOv2 codebook (strict IIA): plain rewrites add zero base perceptual modes on no-KL
($0.64$ vs.\ $0.65$ tuned), whereas \portfolio reaches $1.14$ deployed (\texttt{main-sel}; open-set $2.99$ vs.\ $2.74$) and
$1.30$ codebook-selected (\texttt{cb-sel}, $+0.65{\pm}0.06$; open-set $3.11$).

\makeatletter\@ifpackageloaded{colortbl}{\providecommand{\ourrow}{\rowcolor{gray!12}}}{\providecommand{\ourrow}{}}\makeatother
\providecommand{\method}{MOSAIC}
\begin{table*}[t]
  \centering
  \scriptsize
  \setlength{\tabcolsep}{2.4pt}
  \begin{tabular}{@{}l c c cc cc c@{}}
    \toprule
    model / judge / definition & $P$ & \shortstack{debt@8\\(\% ideal)} & tuned & \method & \shortstack{\method\\$-$ tuned} & \shortstack{\method\\$-$ plain RW} & \shortstack{repaid \%\\(RW / @0.75 / \method)} \\
    \midrule
    \multicolumn{8}{@{}l}{\textbf{SD3.5-M GenEval, no KL}} \\
    verifier / layout $\times$ colour & 124 & 1.95 (39\%) & 3.01 & 4.83 & \textcolor{green!50!black}{\textbf{+1.82\,$\pm$0.15}} & \textcolor{green!50!black}{\textbf{+0.53\,$\pm$0.10}} & 67 / 83 / 93 \\
    verifier / layout only & 124 & 1.47 (42\%) & 2.04 & 2.93 & \textcolor{green!50!black}{\textbf{+0.89\,$\pm$0.10}} & \textcolor{green!50!black}{\textbf{+0.43\,$\pm$0.09}} & 32 / 45 / 61 \\
    \ourrow verifier / DINOv2 (64-seed base) & 124 & 1.91 (60\%) & 1.28 & 2.94 & \textcolor{green!50!black}{\textbf{+1.66\,$\pm$0.27}} & \textcolor{green!50!black}{+0.51\,$\pm$0.24} & 62 / 87 / 87 \\
    verifier / DINOv2 (16-seed base) & 99 & 2.04 (61\%) & 1.30 & 3.23 & \textcolor{green!50!black}{\textbf{+1.95\,$\pm$0.21}} & \textcolor{green!50!black}{\textbf{+0.73\,$\pm$0.19}} & 60 / 83 / 95 \\
    verifier / DreamSim (16-seed base) & 99 & 1.87 (64\%) & 1.06 & 2.42 & \textcolor{green!50!black}{\textbf{+1.36\,$\pm$0.21}} & \textcolor{green!50!black}{\textbf{+0.37\,$\pm$0.13}} & 53 / 62 / 73 \\
    Soft-TIFA / layout $\times$ colour & 112 & 1.76 (37\%) & 2.97 & 4.76 & \textcolor{green!50!black}{\textbf{+1.77\,$\pm$0.19}} & \textcolor{green!50!black}{\textbf{+0.51\,$\pm$0.14}} & 73 / 90 / 101 \\
    Soft-TIFA / layout only & 112 & 1.39 (41\%) & 2.02 & 2.92 & \textcolor{green!50!black}{\textbf{+0.90\,$\pm$0.16}} & \textcolor{green!50!black}{\textbf{+0.39\,$\pm$0.15}} & 38 / 47 / 65 \\
    Soft-TIFA / DINOv2 & 112 & 2.10 (62\%) & 1.27 & 3.03 & \textcolor{green!50!black}{\textbf{+1.77\,$\pm$0.21}} & \textcolor{green!50!black}{\textbf{+0.53\,$\pm$0.16}} & 59 / 79 / 84 \\
    Soft-TIFA / DreamSim & 112 & 1.96 (65\%) & 1.04 & 2.37 & \textcolor{green!50!black}{\textbf{+1.32\,$\pm$0.22}} & \textcolor{green!50!black}{\textbf{+0.34\,$\pm$0.12}} & 50 / 60 / 67 \\
    \midrule
    \multicolumn{8}{@{}l}{\textbf{SD3.5-M GenEval, KL}} \\
    verifier / layout $\times$ colour & 124 & 1.00 (20\%) & 4.02 & 5.01 & \textcolor{green!50!black}{\textbf{+1.00\,$\pm$0.20}} & \textcolor{red!70!black}{$-$0.09\,$\pm$0.16} & 112 / 112 / 99 \\
    verifier / layout only & 124 & 1.00 (28\%) & 2.53 & 3.12 & \textcolor{green!50!black}{\textbf{+0.60\,$\pm$0.13}} & \textcolor{green!50!black}{+0.01\,$\pm$0.10} & 60 / 68 / 59 \\
    \ourrow verifier / DINOv2 (64-seed base) & 124 & 1.08 (35\%) & 1.96 & 3.05 & \textcolor{green!50!black}{\textbf{+1.09\,$\pm$0.27}} & \textcolor{red!70!black}{$-$0.12\,$\pm$0.25} & 113 / 119 / 98 \\
    verifier / DINOv2 (16-seed base) & 99 & 0.93 (30\%) & 2.11 & 3.16 & \textcolor{green!50!black}{\textbf{+1.07\,$\pm$0.25}} & \textcolor{red!70!black}{$-$0.09\,$\pm$0.24} & 123 / 133 / 113 \\
    Soft-TIFA / layout $\times$ colour & 112 & 0.85 (18\%) & 3.95 & 5.12 & \textcolor{green!50!black}{\textbf{+1.14\,$\pm$0.19}} & \textcolor{red!70!black}{$-$0.03\,$\pm$0.15} & 140 / 145 / 137 \\
    Soft-TIFA / layout only & 112 & 0.96 (28\%) & 2.51 & 3.25 & \textcolor{green!50!black}{\textbf{+0.74\,$\pm$0.15}} & \textcolor{green!50!black}{+0.06\,$\pm$0.13} & 70 / 83 / 77 \\
    Soft-TIFA / DINOv2 & 112 & 1.02 (33\%) & 2.03 & 3.24 & \textcolor{green!50!black}{\textbf{+1.23\,$\pm$0.21}} & +0.00\,$\pm$0.15 & 122 / 133 / 119 \\
    verifier / DreamSim (16-seed base)$^\dagger$ & 99 & 1.11 (44\%) & 1.42 & -- & -- & -- & -- \\
    \bottomrule
  \end{tabular}
  \caption{\textbf{On restricted prompts (base $\ge$8 correct), \method\ significantly beats plain rewrites on no-KL GenEval across all restricted-selected judge$\times$definition pairs (and matches plain rewrites on KL GenEval, where plain rewrites already repay the debt).} $k{=}8$, tuned-accuracy target, held-out means. Prompt counts $P$ reflect the base pool size used to determine the $\ge$8-correct restricted subset: $P{=}124$ for the 64-seed base GenEval pool (used for layout $\times$ colour, layout only, and the highlighted 64-seed DINOv2 rows; debt SE $\pm$0.18 no-KL, $\pm$0.13 KL), $P{=}99$ for the 16-seed base GenEval pool (16-seed DINOv2 and DreamSim), and $P{=}112$ for the 16-seed base Soft-TIFA pool. The two highlighted 64-seed DINOv2 rows evaluate all-150 \method\ selection on the 124 restricted prompts (no-KL \method$-$plain RW $+0.51{\pm}0.24$, 95\% CI $[-0.14,+0.89]$; under restricted-124 selection matching the other rows, $+0.68{\pm}0.14$, 95\% CI $[+0.36,+0.93]$). ``@0.75'': rewrites at LoRA~0.75; RW: plain rewrites. $\pm$: leak-free bootstrap SE over prompts ($B{=}500$); \textbf{bold}: 95\% CI excludes 0. $^\dagger$For KL DreamSim, raw PNGs and \texttt{emb\_dreamsim.npz} are absent for 21/23 menu members; only the base-vs-tuned debt ($1.11{\pm}0.16$, 95\% CI $[0.82,1.43]$) is computable offline.}
  \label{tab:colourfree-debt}
\end{table*}

\makeatletter\@ifpackageloaded{colortbl}{\providecommand{\ourrow}{\rowcolor{gray!12}}}{\providecommand{\ourrow}{}}\makeatother
\providecommand{\method}{MOSAIC}
\begin{table*}[t]
  \centering
  \scriptsize
  \setlength{\tabcolsep}{2.4pt}
  \begin{tabular}{@{}l l c cccc cc cc@{}}
    \toprule
    model & codebook regime & base & tuned & \shortstack{plain\\RW} & \shortstack{RW\\@0.75} & \shortstack{RW\\@0.5} & \shortstack{\method\\(main-sel)} & \shortstack{\textbf{\method}\\\textbf{(cb-sel)}} & \shortstack{\method\ (cb)\\$-$ tuned} & \shortstack{\method\ (cb)\\$-$ plain RW} \\
    \midrule
    SD3.5-M GenEval, no KL & strict base-only (IIA) & 2.09 & 0.65 & 0.64 & 1.08 & 1.29 & 1.14 & \textbf{1.30} & \textcolor{green!50!black}{\textbf{+0.65\,$\pm$0.06}} & \textcolor{green!50!black}{\textbf{+0.66\,$\pm$0.07}} \\
    & open-set fixed base & 2.09 & 1.72 & 2.74 & 3.02 & 2.95 & 2.99 & \textbf{3.11} & \textcolor{green!50!black}{\textbf{+1.39\,$\pm$0.11}} & \textcolor{green!50!black}{\textbf{+0.37\,$\pm$0.08}} \\
    \midrule
    SD3.5-M GenEval, KL & strict base-only (IIA) & 2.09 & 1.52 & 1.39 & 1.46 & 1.51 & 1.41 & \textbf{1.57} & \textcolor{green!50!black}{\textbf{+0.05\,$\pm$0.02}} & \textcolor{green!50!black}{\textbf{+0.17\,$\pm$0.06}} \\
    & open-set fixed base & 2.09 & 2.21 & 3.07 & 3.04 & 2.96 & 3.00 & 2.99 & \textcolor{green!50!black}{\textbf{+0.78\,$\pm$0.08}} & \textcolor{red!70!black}{\textbf{$-$0.08\,$\pm$0.02}} \\
    \bottomrule
  \end{tabular}
  \caption{\textbf{A strictly menu-independent DINOv2 codebook built solely from the 64-seed base model confirms \method's perceptual diversity gains without pool dependence.} All $P{=}150$ GenEval prompts, $k{=}8$, tuned-accuracy target; centroids frozen from agglomerative clustering of the 64 base seeds per prompt (mean $C_0{=}7.47$ clusters, $\tau{=}0.34$). \emph{Strict base-only (IIA)}: each correct image is assigned to its nearest base centroid if cosine distance $\le\tau$ and discarded otherwise (strictly satisfies Independence of Irrelevant Alternatives); plain rewrites add zero base-mode recovery on no-KL ($0.64$ vs.\ $0.65$, $-0.01{\pm}0.02$) and lose base modes on KL ($1.39$ vs.\ $1.52$, $-0.12{\pm}0.05$), whereas \method\ recovers significant base perceptual modes on both models. \emph{Open-set fixed base}: images $> \tau$ from every base centroid enter frozen novel clusters; the no-KL ranking \method\ $>$ plain RW $>$ tuned holds significantly ($+1.39{\pm}0.11$ vs.\ tuned, $+0.37{\pm}0.08$ vs.\ plain RW; \method\ selected on \texttt{main}: $+0.25{\pm}0.09$ vs.\ plain RW). \textbf{bold} $\Delta$: 95\% prompt-bootstrap CI excludes 0.}
  \label{tab:iia-codebook}
\end{table*}

\makeatletter\@ifpackageloaded{colortbl}{\providecommand{\ourrow}{\rowcolor{gray!12}}}{\providecommand{\ourrow}{}}\makeatother
\providecommand{\method}{MOSAIC}
\begin{table*}[t]
  \centering
  \scriptsize
  \setlength{\tabcolsep}{2.6pt}
  \begin{tabular}{@{}l l ccc cc c cc@{}}
    \toprule
    model / definition & method & $\Cov_8^{\mathrm{tot}}$ & $\Cov_8^{\mathrm{in}}$ & $\Cov_8^{\mathrm{ext}}$ & \shortstack{total debt\\repaid (\%)} & \shortstack{\textbf{in-support debt}\\\textbf{repaid (\%)}} & \shortstack{in-support\\mass (\%)} & \shortstack{TV vs.\\base $\downarrow$} & \shortstack{JSD\\(bits) $\downarrow$} \\
    \midrule
    \multicolumn{10}{@{}l}{\textbf{SD3.5-M GenEval, no KL} (restricted $P{=}124$, 64-seed base support)} \\
    main (ideal 4.96, $\text{debt}_{\mathrm{in}}$ 3.62) & tuned & 3.01 & 1.34 & 1.66 & 0.0 & 0.0 & 55.2 & 0.858 & 0.766 \\
    & plain rewrites & 4.32 & 1.46 & 2.86 & 67.1 & 3.2 & 46.8 & 0.853 & 0.770 \\
    & rewrites@0.75 & 4.63 & 1.74 & 2.89 & 83.3 & 11.0 & 51.0 & 0.808 & 0.706 \\
    & rewrites@0.5 & 4.85 & 2.07 & 2.79 & 94.5 & 20.0 & 55.1 & 0.740 & 0.623 \\
    \ourrow & \textbf{\method} & \textbf{4.83} & \textbf{2.08} & 2.75 & \textbf{93.2} & \textbf{19.9} & \textbf{55.8} & \textbf{0.739} & \textbf{0.621} \\
    \cmidrule(lr){2-10}
    layout only (ideal 3.51, $\text{debt}_{\mathrm{in}}$ 2.06) & tuned & 2.04 & 1.45 & 0.59 & 0.0 & 0.0 & 77.5 & 0.750 & 0.615 \\
    & plain rewrites & 2.51 & 1.60 & 0.92 & 32.2 & 7.1 & 73.0 & 0.734 & 0.609 \\
    & rewrites@0.75 & 2.71 & 1.81 & 0.90 & 45.3 & 17.2 & 76.0 & 0.687 & 0.535 \\
    & rewrites@0.5 & 2.94 & 2.17 & 0.78 & 61.3 & 34.7 & 81.0 & 0.589 & 0.421 \\
    \ourrow & \textbf{\method} & \textbf{2.93} & \textbf{2.17} & 0.77 & \textbf{60.5} & \textbf{34.3} & \textbf{81.4} & \textbf{0.593} & \textbf{0.424} \\
    \midrule
    \multicolumn{10}{@{}l}{\textbf{SD3.5-M GenEval, KL} (restricted $P{=}124$, 64-seed base support)} \\
    main (ideal 5.02, $\text{debt}_{\mathrm{in}}$ 2.71) & tuned & 4.02 & 2.31 & 1.71 & 0.0 & 0.0 & 72.1 & 0.630 & 0.504 \\
    & plain rewrites & 5.14 & 2.13 & 3.01 & 112.4 & $-$6.5 & 54.7 & 0.726 & 0.608 \\
    & rewrites@0.75 & 5.14 & 2.34 & 2.81 & 112.3 & +1.0 & 57.9 & 0.680 & 0.559 \\
    & rewrites@0.5 & 5.14 & 2.50 & 2.64 & 112.1 & \textbf{+7.1} & 60.4 & \textbf{0.633} & \textbf{0.508} \\
    \ourrow & \method & 5.01 & 2.19 & 2.82 & 100.2 & $-$4.8 & 57.2 & 0.703 & 0.578 \\
    \cmidrule(lr){2-10}
    layout only (ideal 3.53, $\text{debt}_{\mathrm{in}}$ 1.41) & tuned & 2.53 & 2.12 & 0.40 & 0.0 & 0.0 & 90.8 & 0.493 & 0.338 \\
    & plain rewrites & 3.13 & 2.18 & 0.96 & 60.3 & +3.8 & 79.8 & 0.585 & 0.426 \\
    & rewrites@0.75 & 3.21 & 2.40 & 0.81 & 67.6 & +19.6 & 83.6 & 0.523 & 0.354 \\
    & rewrites@0.5 & 3.40 & 2.67 & 0.73 & 87.3 & \textbf{+39.2} & 86.6 & \textbf{0.432} & \textbf{0.268} \\
    \ourrow & \method & 3.12 & 2.23 & 0.89 & 59.4 & +6.9 & 81.4 & 0.566 & 0.402 \\
    \bottomrule
  \end{tabular}
  \caption{\textbf{Separating genuine base-support mode recall ($\Cov_8^{\mathrm{in}}$) from extrinsic rewrite novelty ($\Cov_8^{\mathrm{ext}}$) confirms that LoRA-blended rewrites recover true base modes and reduce TV/JSD toward the base conditional distribution.} Restricted $P{=}124$ prompts, 64-seed base support ($c_{0,m}{>}0$). On no-KL, 91.3\% of plain rewrites' \texttt{main} gain is extrinsic (in-support debt repaid 3.2\%, $\Delta\Cov_8^{\mathrm{in}}{=}+0.11{\pm}0.06$ vs.\ tuned, TV $0.858{\to}0.853$), whereas \method\ recovers 6.2$\times$ more base-support debt (19.9\% \texttt{main}, $\Delta\Cov_8^{\mathrm{in}}{=}\mathbf{+0.72{\pm}0.07}$ vs.\ tuned and $\mathbf{+0.61{\pm}0.07}$ vs.\ plain RW; 34.3\% \texttt{layout}, $\mathbf{+0.72{\pm}0.07}$ vs.\ tuned and $\mathbf{+0.57{\pm}0.05}$ vs.\ plain RW, where 79.5\% of its layout gain is in-support) and lowers TV ($0.858{\to}0.739$ / $0.750{\to}0.593$). On KL, plain rewrites exceed 100\% total debt repaid purely via extrinsic modes while significantly losing base-support modes ($-6.5\%$, $\Delta\Cov_8^{\mathrm{in}}{=}\mathbf{-0.18{\pm}0.08}$, TV $0.630{\to}0.726$), and \method\ (which selects plain rewrites under unconstrained $\Cov_8$) likewise loses base-support modes ($-4.8\%$, $-0.11{\pm}0.07$ n.s., TV $0.703$); only LoRA-blended rewrites (\texttt{@0.5}) significantly recover base modes ($+7.1\%$ \texttt{main}, $\mathbf{+0.19{\pm}0.09}$ vs.\ tuned and $\mathbf{+0.37{\pm}0.07}$ vs.\ plain RW; $+39.2\%$ \texttt{layout}, $\mathbf{+0.55{\pm}0.08}$ vs.\ tuned and $\mathbf{+0.50{\pm}0.07}$ vs.\ plain RW). Paired prompt bootstrap SEs ($B{=}2000$); \textbf{bold}: 95\% CI excludes 0.}
  \label{tab:base-support}
\end{table*}

\FloatBarrier
\twocolumn[{%
  \section{Additional Qualitative Results}
  \label{sec:gallery}
  \noindent\Cref{fig:qual-pref} extends main Fig.~\ref{fig:qual} to all three preference-tuned backbones under joint Soft-TIFA +
  PickScore ($\ge 75\%$ gap) constraints: plain rewrites either suffer sharp PickScore drops (FLUX.1-dev) or lose prompt
  following and aesthetic quality (SD3.5-M PickScore, SDXL DPO), whereas \portfolio's disjoint-seed multi-setting mixes recover
  1.2--2.3$\times$ more distinct correct modes than the tuned model while preserving high PickScore and 8/8 Soft-TIFA correctness.
  \Cref{fig:qual-random} additionally shows two unselected random GenEval prompts on SD3.5-M no-KL.
  \vspace{0.8em}
  \begin{center}
    \captionsetup{type=figure}
    \includegraphics[width=\textwidth]{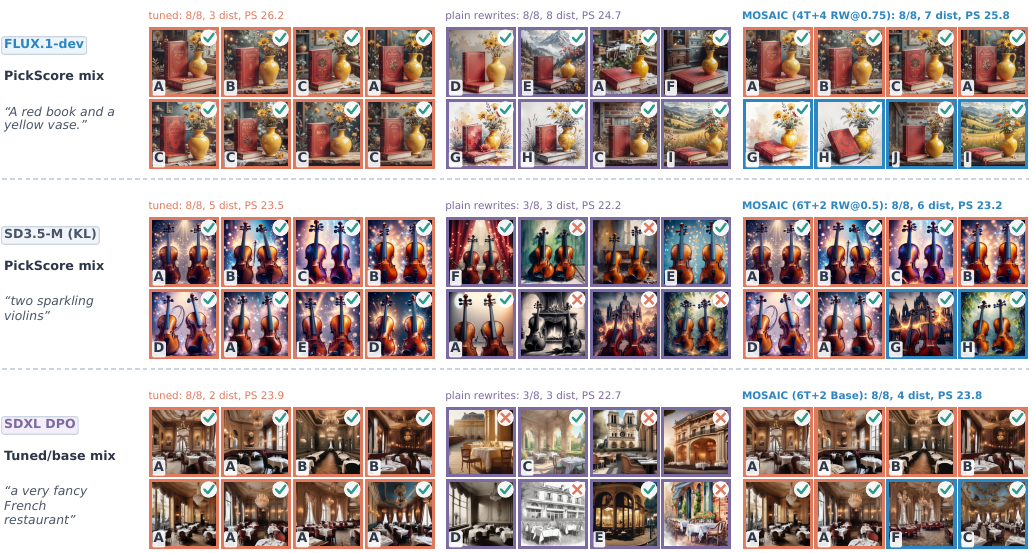}
    \captionof{figure}{\textbf{Quality-constrained multi-setting mixing recovers visual variety across all three preference-tuned backbones while preserving PickScore and Soft-TIFA correctness ($k{=}8$, open prompts).}
    \emph{Row~1} (FLUX.1-dev PickScore, ``A red book and a yellow vase.''): plain rewrites drop PickScore ($26.2{\to}24.7$), whereas \method's disjoint-seed mix (\texttt{4T + 4 RW@0.75}) reaches 7 distinct correct modes (vs.\ 3 tuned) at PickScore $25.8$.
    \emph{Row~2} (SD3.5-M PickScore KL, ``two sparkling violins''): plain rewrites fall to 3/8 Soft-TIFA correctness and PickScore $22.2$, whereas \method\ (\texttt{6T + 2 RW@0.5}) keeps 8/8 correctness, 6 distinct modes, and PickScore $23.2$.
    \emph{Row~3} (SDXL Diffusion-DPO, ``a very fancy French restaurant''): plain rewrites drop to 3/8 correctness and PickScore $22.7$, whereas \method\ (\texttt{6T + 2 Base}) doubles distinct modes over tuned (4 vs.\ 2) at 8/8 correctness and PickScore $23.8$.
    Inside \method's mixed grids, coral frames mark tuned cells and sky-blue frames mark partner-setting cells (disjoint seeds); badges show Soft-TIFA verdicts (\checkmark/$\times$) and bottom-left letters label distinct VLM-attribute modes pooled per row.}
    \label{fig:qual-pref}
  \end{center}
  \vspace{0.2em}
}]

\newcommand{\qualVtwoN}{2}
\newcommand{\qualVtwoMore}{1}
\newcommand{\qualVtwoLess}{0}
\newcommand{\qualVtwoImgNote}{images shown are the 512 px samples used for the metrics}

\begin{figure*}[p]
  \centering
  \includegraphics[width=\textwidth]{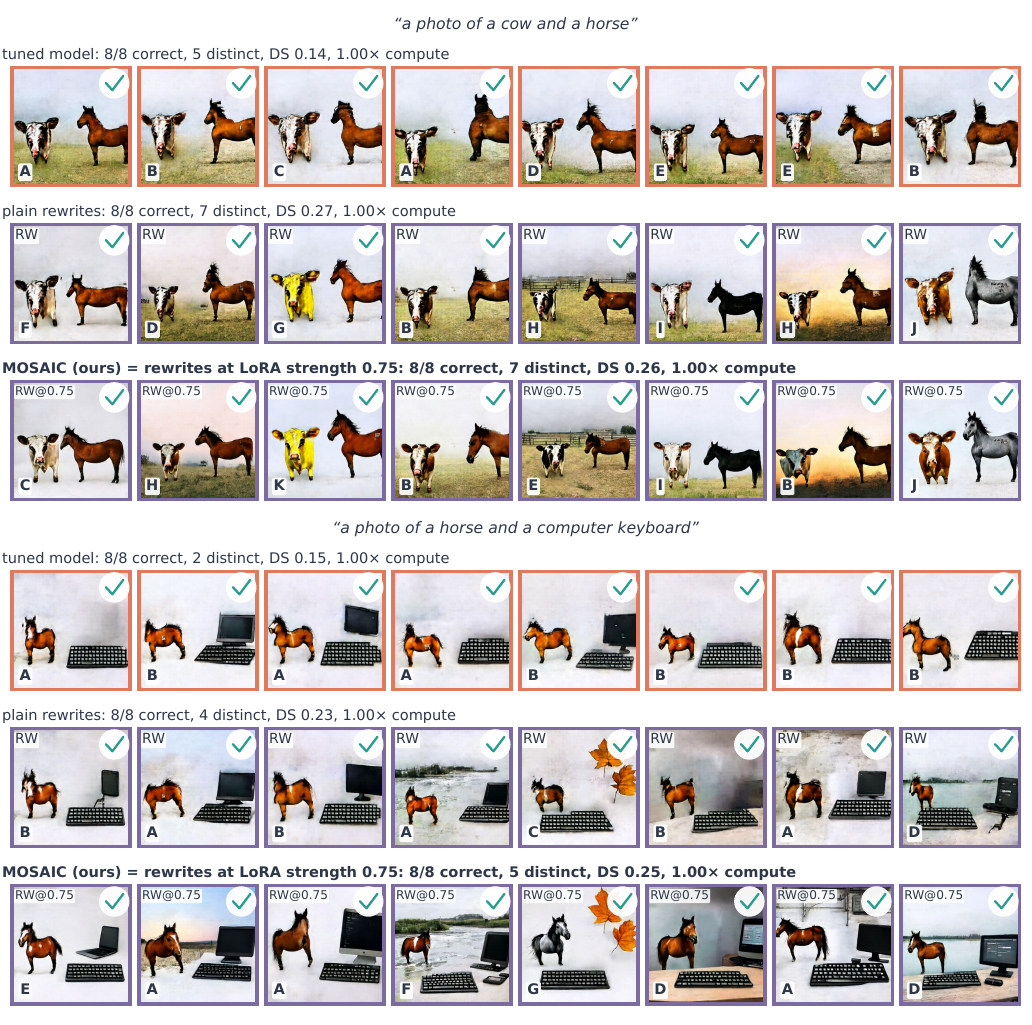}
  \caption{\textbf{On two unselected random GenEval prompts, \method\ ties plain rewrites on the first (7 vs.\ 7; DS 0.26 vs.\ 0.27) and draws one more distinct correct image on the second (5 vs.\ 4; DS 0.25 vs.\ 0.23).} SD3.5-M GenEval no-KL, $k{=}8$, same seeds across rows. Frames: setting of each image; marks: GenEval verdict; letters: distinct correct modes (layout $\times$ colour); DS: mean pairwise DreamSim distance; \qualVtwoImgNote.}
  \label{fig:qual-random}
\end{figure*}

\FloatBarrier
\section{Theory and Proofs}
\label{sec:supp-theory}
\setlength{\abovedisplayskip}{5pt plus 2pt minus 2pt}\setlength{\belowdisplayskip}{5pt plus 2pt minus 2pt}%
\setlength{\topsep}{3pt plus 1pt}%
\let\supporigproof\proof\def\proof{\small\supporigproof}%
\makeatletter\renewcommand\paragraph{\@startsection{paragraph}{4}{\z@}{1.5ex \@plus.5ex \@minus.2ex}{-1em}%
  {\normalfont\normalsize\bfseries}}\makeatother%
\noindent \Cref{sec:supp-tilt} proves the claims of \cref{sec:tilt,sec:debt}; \cref{sec:supp-proofs} proves the guarantee
behind \portfolio's selection rule (\cref{sec:composition}).
\providecommand{\KL}{\mathrm{KL}}\providecommand{\kl}{\mathrm{kl}}\providecommand{\TV}{\mathrm{TV}}

\subsection{What the objective asks for}
\label{sec:supp-tilt}

\paragraph{Notation.} \Cref{s:tilt}, \cref{s:lem-chain} and \cref{s:price} concern a single prompt $x$, so we drop $x$
from the notation: $\pi(y)$ means $\pi(y\mid x)$, and $C$ is the set of correct images for $x$. \Cref{s:debt} averages over
prompts and writes $x$ again. $p_0$ is the base model's distribution over the images
$\mathcal Y$; a model is a distribution $\pi\ll p_0$ (absolutely continuous: it gives zero probability to every set of
images the base never draws). The reward $r$ is bounded, $C\subseteq\mathcal Y$ has $p_0(C)>0$, and the modes $\{C_m\}$ are \emph{any} partition of $C$ (every result holds for all). A
model $\pi$ has accuracy $p_\pi=\pi(C)$, distribution over correct images $\pi_C=\pi(\cdot\mid C)$ and mode shares
$\rho_{\pi,m}=\pi_C(C_m)$ (vector $\rho_\pi$); for the base we write $p_{0,C}$ and $\rho_{0,m}$.
$D^\pi_j=\sum_m[1-(1-\rho_{\pi,m})^j]$ is the expected number of distinct modes among $j$ independent correct images of $\pi$.
One image is correct and in mode $m$ with probability $p_\pi\rho_{\pi,m}$, so a grid of $k$ independent images has
pass@$k(\pi)=1-(1-p_\pi)^k$ and correct variety $\Cov_k(\pi)=\sum_m[1-(1-p_\pi\rho_{\pi,m})^k]$. $\kl(t\|s)=t\log\frac ts+(1-t)\log\frac{1-t}{1-s}$ is the KL between coins with heads probabilities $t$ and $s$, and $\TV$ is
total variation. The main paper's tuned model $L$ is a $\pi$, with $p_L(x)=p_\pi(x)$. KL-regularised tuning solves
\begin{equation}
  \label{s:eq-klrl}
  \max_{\pi\ll p_0}\; J_\beta(\pi)=\E_\pi[r]-\beta\,\KL(\pi\,\|\,p_0),\qquad \beta>0 .
\end{equation}

\paragraph{Assumption (A1).} The reward does not grade correct images: $r=r^\star$ on $C$ and $r\le r^\star$ off $C$.
Binary verifiers and OCR exact match satisfy A1. For GenEval, A1 holds with $C$ the strict-correct images, which are exactly
those that receive the full Flow-GRPO reward.

\paragraph{The optimum keeps the base's variety.} \Cref{s:tilt} proves main \cref{sec:tilt}: the objective asks the tuned
model to be right more often and, among its right images, as varied as the base.

\begin{theorem}[Tilt invariance]
\label{s:tilt}\label{thm:tilt}
Assume A1 and $\beta>0$. Let $\pi^\star_\beta\propto p_0\,e^{r/\beta}$ and $p^\star_\beta=\pi^\star_\beta(C)$.
\begin{enumerate}[nosep,leftmargin=*,label=(\roman*)]
  \item $\pi^\star_\beta$ is the unique maximiser of \cref{s:eq-klrl}, and
  $J_\beta(\pi^\star_\beta)-J_\beta(\pi)=\beta\,\KL(\pi\|\pi^\star_\beta)$.
  \item $\pi^\star_\beta(\cdot\mid C)=p_0(\cdot\mid C)$, so $\rho_{\pi^\star_\beta,m}=\rho_{0,m}$ and
  $D^{\pi^\star_\beta}_j=D^{0}_j$ for every partition and every $j$.
  \item $p^\star_\beta\ge p_0(C)$, non-increasing in $\beta$. If $r\le r^\star-\delta$ off $C$ for some $\delta>0$, then
  $\pi^\star_\beta\to p_0(\cdot\mid C)$ as $\beta\to0$.
  \item $\Cov_k(\pi^\star_\beta)\ge\Cov_k(p_0)$ and pass@$k(\pi^\star_\beta)\ge$ pass@$k(p_0)$, for all $k$ and partitions.
  \item At $\beta=0$, every $\pi$ with $\pi(C)=1$ is optimal, whatever its $\pi_C$.
\end{enumerate}
\end{theorem}

\begin{proof}
\emph{Idea:} the objective is a constant minus $\beta\,\KL(\pi\|\pi^\star_\beta)$, and the weight $e^{r/\beta}$ is
constant on $C$.
\emph{(i)} $Z_\beta=\E_{p_0}[e^{r/\beta}]$ is finite and positive as $r$ is bounded, and
$\log\frac{d\pi^\star_\beta}{dp_0}=\frac r\beta-\log Z_\beta$ is bounded, so $\pi\ll p_0$ iff $\pi\ll\pi^\star_\beta$.
Insert $\log\frac{d\pi}{dp_0}=\log\frac{d\pi}{d\pi^\star_\beta}+\log\frac{d\pi^\star_\beta}{dp_0}$ into $\KL(\pi\|p_0)$
and substitute into $J_\beta$; the reward terms cancel: $J_\beta(\pi)=\beta\log Z_\beta-\beta\,\KL(\pi\|\pi^\star_\beta)$
(both sides are $-\infty$ if $\KL(\pi\|p_0)=\infty$). As $\KL(\pi\|\pi^\star_\beta)\ge0$, with equality iff
$\pi=\pi^\star_\beta$, this gives uniqueness, $J_\beta(\pi^\star_\beta)=\beta\log Z_\beta$ and the gap.

\emph{(ii)} By A1, $d\pi^\star_\beta/dp_0=e^{r^\star/\beta}/Z_\beta=c$ on $C$, a constant. So $\pi^\star_\beta(A)=c\,p_0(A)$
for $A\subseteq C$; dividing by $\pi^\star_\beta(C)=c\,p_0(C)$ gives $\pi^\star_\beta(A\mid C)=p_0(A\mid C)$. Mode shares and
$D_j$ depend only on this conditional distribution.

\emph{(iii)} Splitting $Z_\beta$ over $C$ and $C^c$ in $p^\star_\beta=e^{r^\star/\beta}p_0(C)/Z_\beta$ gives
$p^\star_\beta=1/(1+\epsilon_\beta)$ with $\epsilon_\beta=\E_{p_0}[e^{(r-r^\star)/\beta}\mathbb 1_{C^c}]/p_0(C)$. By A1 the exponent is $\le0$, so $\epsilon_\beta\le p_0(C^c)/p_0(C)$, which gives $p^\star_\beta\ge p_0(C)$. The exponent
$(r-r^\star)/\beta\le0$ moves towards $0$ as $\beta$ grows, so $\epsilon_\beta$ is non-decreasing and $p^\star_\beta$
non-increasing in $\beta$. With a gap $\delta$, $\epsilon_\beta\le e^{-\delta/\beta}/p_0(C)\to0$, so $p^\star_\beta\to1$; as
$\pi^\star_\beta=p^\star_\beta\,p_0(\cdot\mid C)+(1-p^\star_\beta)\,\pi^\star_\beta(\cdot\mid C^c)$ by (ii),
$\TV(\pi^\star_\beta,p_0(\cdot\mid C))\le1-p^\star_\beta\to0$.

\emph{(iv)} One image of $\pi^\star_\beta$ is correct and in mode $m$ with probability $p^\star_\beta\rho_{0,m}$ by (ii),
which is at least the base's $p_0(C)\rho_{0,m}$ by (iii). $\Cov_k=\sum_m[1-(1-q_m)^k]$ and pass@$k=1-(1-\sum_mq_m)^k$ are
non-decreasing in each such probability $q_m$.

\emph{(v)} At $\beta=0$, $J_0(\pi)=\E_\pi[r]$. By A1, $\E_\pi[r]\le r^\star$ for every $\pi$, with equality when $\pi(C)=1$.
\end{proof}

\noindent By \cref{s:tilt}(v), at $\beta=0$ the unregularised objective $J_0(\pi)=\E_\pi[r]$ is \emph{indifferent}
among all $100\%$-accurate distributions $\pi$ with $\pi(C)=1$, including complete collapse onto a single correct mode.
Taking the $\beta\to0^+$ limit $p_0(\cdot\mid C)$---the rejection sampler that draws base images until the verifier
accepts---is therefore a \emph{normative equal-accuracy reference} rather than a requirement enforced by the $\beta=0$
objective itself (main \cref{sec:tilt}). Part~(ii) is Remark~4.3 of~\cite{gxchen2026klmodecollapse}; our contribution is its
consequence for correct variety (part~(iv)), the KL price of departing from it (\cref{s:price}), and its measurement
(variety debt).

\begin{remark}[Online GRPO advantage normalization and dynamic KL decay]
\label[remark]{s:rem-grpo}
A \emph{fixed} (policy-independent) per-prompt affine transformation $\tilde r(y\mid x)=a_x\,r(y\mid x)+b_x$ with $a_x>0$
changes \cref{s:eq-klrl} only by dropping the constant $b_x$ and rescaling $\beta\mapsto\beta/a_x$, which leaves
\cref{s:tilt}(ii) and (iv) intact. Online GRPO (including Flow-GRPO~\cite{liu2025flowgrpo}), however, does \emph{not} apply
a fixed affine map: for binary correctness rewards $r\in\{0,1\}$, it standardizes rewards using the \emph{current} policy's
per-prompt mean $\mu_x(\pi)=p_\pi(x)$ and standard deviation $\sigma_x(\pi)=\sqrt{p_\pi(x)(1-p_\pi(x))}$, replacing $r$ by
$A_x(y;\pi)=(r(y)-\mu_x(\pi))/\sigma_x(\pi)$ (stabilized by a small $\varepsilon>0$ in practice) while keeping the KL
penalty weight fixed at $\beta$. Multiplying the reward gradient by $1/\sigma_x(\pi)$ at fixed $\beta$ makes the effective
KL weight on prompt $x$ policy-dependent:
\begin{equation}
  \label{s:eq-grpo-beta}
  \begin{aligned}
    \beta_{\mathrm{eff}}(x;\pi) &= \beta\,\sigma_x(\pi) \\
    &= \beta\sqrt{p_\pi(x)\bigl(1-p_\pi(x)\bigr)} \xrightarrow{\,p_\pi(x)\to 1\,} 0.
  \end{aligned}
\end{equation}
Thus the online GRPO update is not the gradient of a static fixed-$\beta$ objective \cref{s:eq-klrl}: as accuracy rises on
prompt $x$, $\beta_{\mathrm{eff}}(x;\pi)$ dynamically anneals toward zero (e.g.\ at $p_\pi(x)=0.95$, $\sigma_x(\pi)\approx 0.22$,
cutting the effective KL penalty nearly fivefold; at $p_\pi(x)=0.99$, $\sigma_x(\pi)\approx 0.10$). In finite-group GRPO
(group size $G$), a dichotomous regime applies near saturation: mixed groups (containing both correct and incorrect draws)
amplify reward gradients by $1/\hat\sigma_x$ and experience this KL decay, whereas all-correct groups have $\hat\sigma_x=0$
and $A_i=0$ so the KL gradient acts alone, partially counteracting collapse once a prompt saturates. Combined with the small
static KL cost of mode deletion (\cref{s:price}), this dynamic KL decay provides a concrete algorithmic mechanism for why
KL-regularized Flow-GRPO checkpoints still collapse on high-accuracy prompts and incur $14\text{--}20\%$ variety debt
(main \cref{fig:debt}, \cref{tab:debt-repaid}).
\end{remark}

\paragraph{Graded preference rewards.} Part~(ii) relies on flat-reward Assumption~A1. Graded preference rewards
(PickScore~\cite{kirstain2023pickapic}, HPSv2.1, Pick-a-Pic, or continuous VLM probabilities) violate A1 because $r$ varies
across correct images: the proof of (i) still holds, yielding $\pi^\star_\beta(\cdot\mid C)\propto p_{0,C}\,e^{r/\beta}$,
so the objective \emph{intentionally sharpens} the conditional distribution toward higher-scoring correct images rather than
preserving $p_{0,C}$. On SD3.5-M PickScore, standardizing the reward as in Flow-GRPO into $A$, weighting each correct base
image by $w=e^{A/\beta}$, and dividing the effective sample size $(\sum w)^2/\sum w^2$ by the number of correct base images
yields a median of just $6.3\%$ over 95 prompts at the released $\beta=0.01$ (vs.\ $16\%$ at $\beta=0.1$, $90\%$ at $\beta=1$,
and $99.9\%$ at $\beta=10$). On preference-tuned models, comparing $\Cov_k(L)$ against the equal-accuracy base reference
$R_k(L)$ therefore measures \emph{preference-induced variety shortfall} relative to the base rather than unintended zero-debt
collapse, motivating the preference-quality-constrained frontier in \cref{sec:supp-uniform} (\cref{tab:quality-supp}).

\paragraph{The KL price of collapse.} \Cref{s:price} proves main \cref{sec:tilt}'s claim that the KL penalty protects
variety weakly: removing correct modes costs only a binary KL.

\begin{lemma}[KL over a partition]
\label[lemma]{s:lem-chain}
For $\pi\ll\nu$ and a countable partition $\{A_i\}$ of $\mathcal Y$, with $\pi_{A_i}=\pi(\cdot\mid A_i)$ and
$\nu_{A_i}=\nu(\cdot\mid A_i)$, the chain rule
$\KL(\pi\|\nu)=\sum_i\pi(A_i)\log\frac{\pi(A_i)}{\nu(A_i)}+\sum_i\pi(A_i)\KL(\pi_{A_i}\|\nu_{A_i})$ holds (parts with
$\pi(A_i)=0$ omitted). As the second sum is $\ge0$, $\KL(\pi\|\nu)$ is at least the KL between the parts' probabilities
(data processing).
\end{lemma}
\begin{proof}
On $A_i$, $\frac{d\pi}{d\nu}=\frac{\pi(A_i)}{\nu(A_i)}\frac{d\pi_{A_i}}{d\nu_{A_i}}$. Take logarithms, integrate over $A_i$
under $\pi$ and sum.
\end{proof}

\begin{theorem}[The KL price of collapse]
\label{s:price}\label{thm:price}
\begin{enumerate}[nosep,leftmargin=*,label=(\roman*)]
  \item For $S\subseteq\mathcal Y$ with $p_0(S)=s\in(0,1)$, $\min\{\KL(\pi\|p_0):\pi(S)=t\}=\kl(t\|s)$, attained by
  $t\,p_0(\cdot\mid S)+(1-t)\,p_0(\cdot\mid S^c)$. Deleting $S$ ($t=0$) costs $\log\frac1{1-s}$.
  \item Let $\pi$ have accuracy $p>0$, and let $S$ be a set of correct modes with $s=p_0(S\mid C)$ and $t=\pi(S\mid C)$.
  Then
  \begin{equation}
    \label{s:eq-price}
    \KL(\pi\|p_0)\ \ge\ \kl\bigl(p\,\|\,p_0(C)\bigr)+p\,\kl(t\|s).
  \end{equation}
  \item Under A1, $J_\beta(\pi^\star_\beta)-J_\beta(\pi)\ge\beta\,p\,\kl(t\|s)$.
\end{enumerate}
\end{theorem}

\begin{proof}
\emph{Idea:} merging images into ``in $S$'' and ``not in $S$'' can only lower KL, and one distribution loses nothing.
\emph{(i)} \Cref{s:lem-chain} with $\{S,S^c\}$ gives $\KL(\pi\|p_0)\ge\kl(t\|s)$ if $\pi(S)=t$. The stated mixture has
$\pi(S)=t$ and density $t/s$ on $S$ and $(1-t)/(1-s)$ on $S^c$, so its KL is exactly $\kl(t\|s)$. Finally,
$\kl(0\|s)=\log\frac1{1-s}$.

\emph{(ii)} \Cref{s:lem-chain} with $\{C,C^c\}$ gives
$\KL(\pi\|p_0)=\kl(p\|p_0(C))+p\,\KL(\pi_C\|p_{0,C})+(1-p)\,\KL(\pi_{C^c}\|p_{0,C^c})$. Drop the last term ($\ge0$). Inside
$C$, \cref{s:lem-chain} with $\{S,C\setminus S\}$ gives $\KL(\pi_C\|p_{0,C})\ge\kl(t\|s)$.

\emph{(iii)} By \cref{s:tilt}(i) the gap is $\beta\,\KL(\pi\|\pi^\star_\beta)$. Step (ii) with $\pi^\star_\beta$ in place of
$p_0$, and $\pi^\star_\beta(\cdot\mid C)=p_{0,C}$ (\cref{s:tilt}(ii)), give
\begin{equation}
  \label{s:eq-gapC}
  J_\beta(\pi^\star_\beta)-J_\beta(\pi)\ \ge\ \beta p\,\KL(\pi_C\|p_{0,C})\ \ge\ \beta p\,\kl(t\|s).\qedhere
\end{equation}
\end{proof}

\noindent The marginal-KL price is small. Deleting correct modes that hold half of the base's correct mass while preserving
the relative proportions of the remaining correct modes costs $\kl(0\|\tfrac12)=\log 2\approx 0.69$ nats, and
$0.95\times0.69\approx 0.66$ nats inside a model that is right 95\% of the time. At the GenEval recipe's $\beta=0.04$, this
equals $0.026$ in unnormalized reward (2.6 points of accuracy) under static marginal KL---and under online GRPO's per-prompt
advantage normalization (\cref{s:rem-grpo}), where $\beta_{\mathrm{eff}}(x;\pi)=\beta\sqrt{p_\pi(1-p_\pi)}\approx 0.0087$ at
$p_\pi=0.95$, the marginal-KL price shrinks further to $0.0057$ in raw reward (0.6 points of accuracy).

\begin{remark}[Path KL vs.\ marginal image KL]
\label[remark]{s:rem-pathkl}
The results above regularize the marginal image KL $\KL(\pi\|p_0)$, whereas practical flow and diffusion RL trainers (DDPO,
DPOK, Flow-GRPO, DPPO, DPO) typically regularize the trajectory (path) KL $\KL(P_\pi\|P_0)$ between denoising distributions,
alongside ratio clipping and per-prompt advantage normalization. Three points clarify the relationship:
(i)~\emph{Lower bound only via data processing.} By the data-processing inequality, $\KL(\pi\|p_0)\le\KL(P_\pi\|P_0)$, so
marginal image KL is a \emph{lower bound} on trajectory KL. Consequently, \cref{s:price}'s lower bound carries over to path
KL---deleting correct modes holding base conditional mass $s=\tfrac12$ under path-KL regularization costs \emph{at least}
$\log 2$ nats (at least $p\log 2$ nats inside a model of accuracy $p$). Data processing does \emph{not}, however, preserve
an upper bound on the path-KL cost of mode deletion; trajectory divergence can strictly exceed terminal image KL.
(ii)~\emph{Schedule-dependent bias.} Under memoryless noise schedules, Adjoint Matching~\cite{domingoenrich2025adjoint}
recovers the exact marginal Gibbs tilt $\pi^\star_\beta(y)\propto p_0(y)e^{r(y)/\beta}$, so \cref{s:tilt} applies verbatim.
Under the non-memoryless SDE/ODE schedules used by standard Flow-GRPO, DPPO, and DPO trainers, path-KL regularization biases
the terminal distribution away from the marginal Gibbs tilt toward trajectories with lower path divergence.
(iii)~\emph{Role of $R_k(L)$.} Accordingly, the marginal-KL ideal $R_k(L)$ (\cref{s:debt}) is exact under memoryless
schedules and serves as a principled, algorithm-independent \emph{normative equal-accuracy yardstick} for general path-KL
trainers.
\end{remark}

\paragraph{Variety debt.} We restate main Eq.~(\ref{eq:debt}). From here on the prompt $x$ is written again:
$p_\pi(x)$, $\rho_{0,m}(x)$ and $D^\pi_j(x)$ are the quantities above on prompt $x$, and $\Cov_k(\pi)$ is averaged over
prompts.

\begin{definition}[Variety debt]
\label[definition]{s:debt}
For a model $\pi$ with per-prompt accuracy $p_\pi(x)$, let $\mathrm{Debt}_k(\pi)=R_k(\pi)-\Cov_k(\pi)$ with
\begin{equation*}
  R_k(\pi)=\E_x\sum_m\bigl[1-(1-p_\pi(x)\rho_{0,m}(x))^k\bigr].
\end{equation*}
\end{definition}

\noindent $R_k(\pi)$ is the correct variety of a model right as often as $\pi$ on every prompt that draws correct images
like the base. Properties:
\begin{itemize}[nosep,leftmargin=*]
  \item \emph{The ideal is an optimum.} With a reward gap, $p^\star_\beta$ is continuous and runs from $p_0(C\mid x)$
  ($\beta\to\infty$) to $1$ ($\beta\to0$). If $p_0(C\mid x)<p_\pi(x)<1$, the ideal is the optimum at the $\beta_x$ with
  $p^\star_{\beta_x}=p_\pi(x)$ (\cref{s:tilt}(ii)); at the ends, a limit.
  \item \emph{The optimum has zero debt}: $\rho_{\pi^\star_\beta}=\rho_0$ (\cref{s:tilt}(ii)), so $R_k$ and $\Cov_k$ agree
  term by term.
  \item \emph{The debt never charges accuracy.} Let $N\sim\mathrm{Bin}(k,p_\pi(x))$ count a grid's correct images. Given
  $N=j$, they are $j$ independent draws from $\pi_C$, so $\Cov_k(\pi)=\E_x\E_N[D^\pi_N(x)]$; the ideal has the same $N$
  and draws from $p_{0,C}$, so $R_k(\pi)=\E_x\E_N[D^0_N(x)]$. Hence
  \begin{equation}
    \label{s:eq-debtdec}
    \mathrm{Debt}_k(\pi)=\E_x\,\E_N\bigl[D^0_N(x)-D^\pi_N(x)\bigr]:
  \end{equation}
  lost variety among correct images, weighted by how many correct images the grid holds.
\end{itemize}

\paragraph{Estimation.} Take two independent pools of images for a prompt, one from the base and one from $\pi$. Let
the base pool hold $N_0$ correct images ($c_{0,m}$ of them in mode $m$), and let $X$ of the $n$ images of $\pi$ be
correct. With
$\widehat D^0_j=\sum_m[1-\binom{N_0-c_{0,m}}{j}/\binom{N_0}{j}]$, the estimator
\begin{equation}
  \label{s:eq-debtest}
  \widehat R_k=\sum_{j=0}^k\frac{\binom{X}{j}\binom{n-X}{k-j}}{\binom nk}\,\widehat D^0_j
\end{equation}
is unbiased for prompts with $N_0\ge k$; $\widehat R_k-\widehat\Cov_k$ (main Eq.~(\ref{eq:est})) estimates the debt.
$D^0_j$ is non-decreasing in $j$, so replacing $\widehat D^0_j$ by $\widehat D^0_{\min(j,N_0)}$ bounds the debt from below on
all prompts. As a known-answer test, the base against itself on disjoint seed halves gives debt $+0.000$ at $k{=}2$ and
$+0.004$ at $k{=}4$.
\begin{proof}[Why $\widehat R_k$ is unbiased]
(1)~Given $X$, the weight of $\widehat D^0_j$ is the chance that $k$ random images of the $n$ hold $j$ correct ones;
averaged over $X\sim\mathrm{Bin}(n,p_\pi)$ it is $P(N{=}j)$; (2)~given $N_0\ge j$, the correct base images are independent
draws from $p_{0,C}$, so $\widehat D^0_j$ (main Eq.~(\ref{eq:est}) on them) has mean $D^0_j$; (3)~the pools are
independent, so $\E[\widehat R_k]=\E_N[D^0_N]=R_k$ by \cref{s:eq-debtdec}.
\end{proof}

\paragraph{Debt repaid.} For a grid $G$ (counts $a_j$ over menu settings) at the tuned-accuracy target, we report
$\mathrm{Repaid}_k(G)=[\Cov_k(G)-\Cov_k(L)]/\mathrm{Debt}_k(L)$. Above 100\%, $G$ is more varied than the objective's
optimum. We also report the residual debt $R_k(G)-\Cov_k(G)$. Here $R_k(G)$ uses the law of $G$'s number of correct images, a
sum of independent coins with different heads probabilities (Poisson-binomial). The selection rule of main
\cref{sec:composition} never uses the base's mode shares $\rho_0$, so it is not fitted to the debt.

\providecommand{\Cov}{\mathrm{Cov}}\providecommand{\E}{\mathbb{E}}

\subsection{Guarantee for the selection rule}
\label{sec:supp-proofs}

\paragraph{Grids over a menu of settings.} A setting $j$ of the menu $\mathcal J$ draws images independently from a
distribution $\pi_j$. On prompt $x$, one of its images is correct and in mode $m$ with probability
$q_{j,m,x}=p_{\pi_j}(x)\rho_{\pi_j,m}(x)$ (notation of \cref{sec:supp-tilt}) and misses mode $m$ with probability
$F_{j,m,x}=1-q_{j,m,x}$. Its accuracy on $x$ is $p_{j,x}=\sum_mq_{j,m,x}$, and $p_j=\E_xp_{j,x}$. A grid is a vector of
image counts $a\in\mathbb N^{\mathcal J}$ (the shares $s$ of main Alg.~\ref{alg:portfolio}) with $k=\sum_ja_j$ images, all
independent given $x$. The grid misses mode $m$ only if every one of its images misses it, so its correct variety and
accuracy ($\Cov_k(s)$ and $A_k(s)$ in the main paper) are $\Cov(a)=\E_x\sum_m[1-\prod_jF_{j,m,x}^{\,a_j}]$ and
$A(a)=\frac1k\sum_ja_jp_j$. ($\Cov$, not $C$, which denotes the correct images.)

\begin{proposition}[Guarantee for the selection rule]\label[proposition]{s:port}
Over multisets of images, $\Cov$ and, for every $\lambda\ge0$, $G_\lambda=\Cov+\lambda kA$ (with $kA(a)=\sum_ja_jp_j$
modular and non-negative) are monotone submodular and vanish at $\emptyset$. Greedy addition of $k$ images by marginal gain
of $G_\lambda$ attains at least $(1-1/e)\max\{G_\lambda(a):\sum_ja_j=k\}$.
\end{proposition}

\begin{proof}
\emph{Idea:} one more image adds less to a grid that already holds more.
1.~Adding one image of setting $j$ to a grid with counts $n$ multiplies each miss probability by $F_{j,m,x}$, so
the gain is $\Delta_j(n)=\E_x\sum_mq_{j,m,x}\prod_iF_{i,m,x}^{\,n_i}\ge0$: $\Cov$ is monotone, and $\Cov(\emptyset)=0$.
2.~Each $F_{i,m,x}\in[0,1]$, so $\Delta_j(n)$ is non-increasing in every count $n_i$ (diminishing returns). 3.~The term
$\lambda\sum_ja_jp_j$ adds the constant $\lambda p_j\ge0$ to every gain of setting $j$, so $G_\lambda$ keeps both properties
and $G_\lambda(\emptyset)=0$. 4.~Choosing $k$ images is a cardinality constraint on a ground set with $k$ copies of every
setting. Adding a copy of $j$ to a subset gains $\Delta_j$ at smaller counts, hence at least as much (step 2). So the set
function is submodular, and the greedy bound of~\cite{nemhauser1978analysis} applies.
\end{proof}

\paragraph{What is not guaranteed.} The accuracy-targeted problem (maximise $\Cov$ subject to $\sum_ja_j=k$ and
$A(a)\ge t$) adds a covering-type constraint, for which greedy carries no $1-1/e$ guarantee. The selection rule
(\cref{sec:supp-method}), which sweeps $\lambda$ and keeps the most varied candidate that meets the target, is thus a
heuristic, but close to exact in practice. At $k{=}4$ on the 150 GenEval prompts with the 19 base settings, its penalized
objective $G_\lambda$ is within 0.029 modes (no-KL LoRA) and 0.059 modes (KL LoRA) of the exact optimum over all 7315 ways
to split the 4 images among the settings, for every $\lambda$ tested.

\end{document}